%% file: arxiv.tex
\documentclass[10pt,twocolumn,letterpaper]{article}

\usepackage[pagenumbers]{cvpr}      

\input{preamble}
\definecolor{cvprblue}{rgb}{0.21,0.49,0.74}
\usepackage[breaklinks,colorlinks,allcolors=cvprblue]{hyperref}
\usepackage{amsmath}
\usepackage{amssymb}
\usepackage{algorithm}
\usepackage{algpseudocode}
\usepackage{graphicx}
\usepackage[T1]{fontenc}
\usepackage{tcolorbox}
\tcbuselibrary{skins,breakable}

\title{GaIR-Agent: Gaussian Inverse Rendering via Closed-Loop Reasoning and Physical Refinement}

\author{
Siming Li$^{1*}$ \quad
Renkai Luo$^{1,2*}$ \quad
Cheng Dai$^{1}$ \quad
Guanfeng Tang$^{1}$\\[0.5em]
$^{1}$AIR, Tsinghua University \quad
$^{2}$Qiuzhen College, Tsinghua University\\[0.3em]
{\small $^{*}$Equal contribution.}
}

\begin{document}
\maketitle
\input{fig/teaser}
\input{sec/0_abstract}    
\input{sec/1_introduction}
\input{sec/2_related_works}
\input{sec/3_method}
\input{sec/4_experiments}
\input{sec/5_conclusion}

\section*{LLM Usage Statement}

We used OpenAI's ChatGPT and Codex to assist with language editing,
LaTeX formatting, and code review. In GaIR-Agent, Qwen3.8-27B served as the
vision-language backbone for scene analysis, material diagnosis,
and optimization planning. The authors reviewed the
AI-assisted content and take full responsibility for the
methodology, implementation, reported results, interpretations,
and final manuscript.

{
    \small
    \bibliographystyle{ieeenat_fullname}
    \bibliography{main}
}

\input{sec/X_suppl}

\end{document}

%% file: preamble.tex
\usepackage{cuted} 

\usepackage{currfile} 

\usepackage{caption} 

%% file: fig/teaser.tex
\begin{strip}
\centering
\includegraphics[width=\linewidth,pagebox=cropbox]{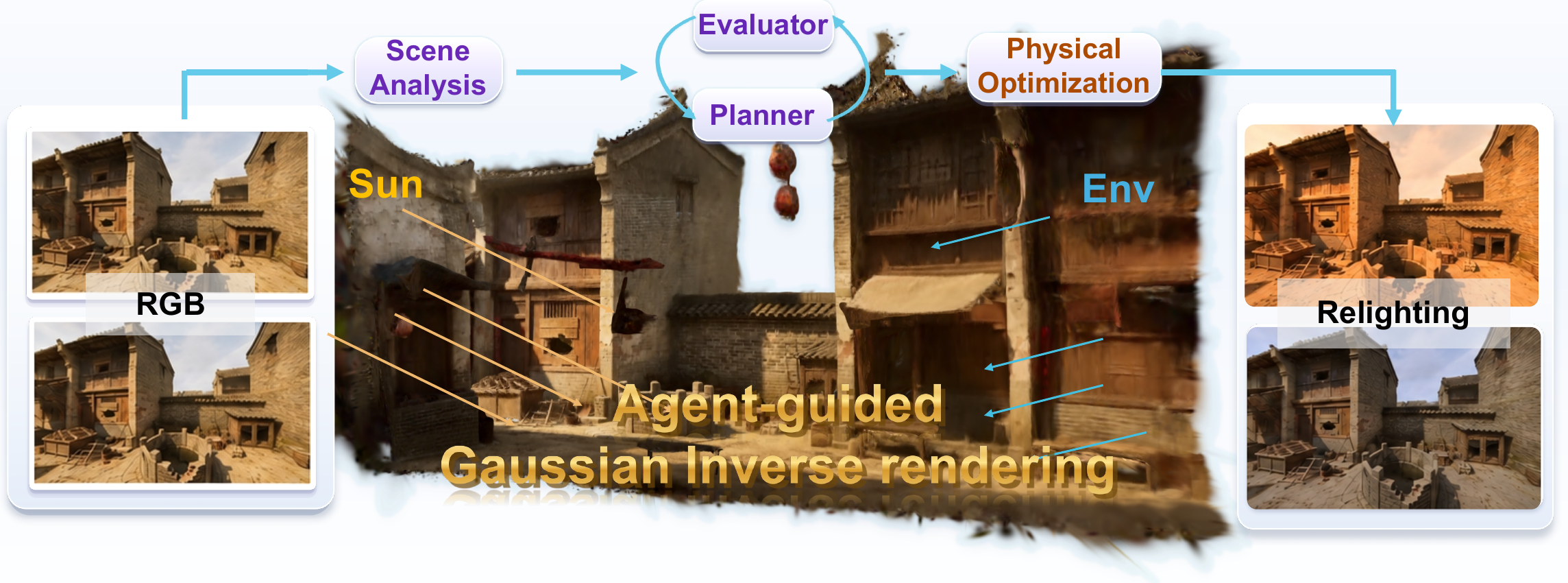}
\captionof{figure}{\textbf{Agent-guided Gaussian inverse rendering.}
From posed RGB images and Gaussian geometry, GaIR-Agent recovers
editable scene materials and illumination through agent-guided
physically based optimization. The example demonstrates controllable
relighting of a large-scale outdoor Gaussian scene by independently
adjusting sunlight and environment illumination while keeping the
recovered materials fixed.
}
\label{fig:teaser}
\end{strip}

%% file: sec/0_abstract.tex
\begin{abstract}
Recovering editable materials and illumination from 3D Gaussian scenes
is challenging because photometric fitting can entangle these factors,
while dense material supervision incurs substantial generation costs.
We propose GaIR-Agent, the first agentic framework for Gaussian
inverse rendering, which couples visual reasoning with physically
based optimization to adapt supervision and fitting to scene evidence.
A Scene Analysis Agent initializes illumination and groups related
views for joint material-target generation. An Evaluator Agent diagnoses
attribute-specific defects through explicit scoring rules, while a
Planner Agent integrates visual evidence, optimization feedback, and
fitting priors to select group--attribute supervision and configure
the optimization strategy for each round. Emitter-Aware Physical
Optimization (EAPO) further improves material--lighting separation
through source calibration and scene-specific light transport under
accumulated material constraints.
On FIPT-Synthetic and NeuSky Synthetic, GaIR-Agent achieves
state-of-the-art relighting, outperforming the external baselines
in PSNR, LPIPS, and MAE on both benchmarks. Compared with the corresponding non-agentic pipeline, GaIR-Agent
further improves relighting quality and simultaneously reduces
measured material-target generation time by 85.6\% indoors and
90.2\% outdoors, substantially lowering the overall runtime. Time- and step-matched ablations show that EAPO
improves material recovery and relighting beyond the gains from
additional fitting alone.
\end{abstract}

%% file: sec/1_introduction.tex
\section{Introduction}
\label{sec:intro}

Recent generative models, including Marble, can create visually realistic
3D worlds from text, images, or videos~\cite{marble,flashworld,generativegs,cat3d,wonderworld}.
3D Gaussian Splatting (3DGS)~\cite{gaussiansplatting} offers an explicit
representation and efficient rendering for such environments.
Conventional 3DGS focuses on appearance fitting without explicitly
separating surface materials from scene
illumination~\cite{gaussiansplatting,Liang_2024_CVPR_GSIR,r3dg}.
Lighting effects and shadows are often baked into the appearance
representation, making physically consistent material editing and
scene relighting challenging~\cite{Liang_2024_CVPR_GSIR,r3dg,gaussianshader,svgir}.

Gaussian inverse rendering extends 3D Gaussians with material attributes
such as albedo, roughness, and metallicity, enabling joint estimation
of materials and illumination through physically based rendering
(PBR)~\cite{Liang_2024_CVPR_GSIR,r3dg,svgir,irgs,gigs,ghpt,Niu_2026_CVPR,irhgp}.
However, material--lighting decomposition remains inherently
ambiguous~\cite{nerfactor,neilf,neilfpp,tensoir,invrender}.
Pretrained RGB-to-material models~\cite{Liang_2025_CVPR,NVIDIA_2025_CosmosDiffusionRenderer}
provide material priors as pseudo-supervision~\cite{Niu_2026_CVPR,irhgp},
but dense predictions are costly and may contain errors.
Scene-level inverse rendering for editable 3D worlds further calls
for coordinating light initialization, supervision allocation, and
optimization across diverse scenes.

Meanwhile, advances in vision-language models (VLMs) and visual
reasoning tools~\cite{clip,blip2,llava,visprog} have introduced a new
paradigm for inverse graphics~\cite{blenderalchemy,sage,mllmsplat,liver}.
Methods such as VIGA and Thinking in
Blender~\cite{viga,thinkinginblender} construct editable 3D scenes
through iterative code generation. Their reasoning loops operate
on executable scene programs. For Gaussian inverse rendering,
this reasoning can instead guide material supervision and continuous
optimization, retaining the explicit representation and efficient
rendering of 3DGS~\cite{gaussiansplatting}.

Motivated by this, we propose \textbf{GaIR-Agent}, the first agentic
framework for Gaussian inverse rendering, coupling vision-language
reasoning with physically based rendering and optimization for editable
3D scenes (Fig.~\ref{fig:teaser}). The Scene Analysis Agent initializes
illumination and groups related views; the Evaluator Agent diagnoses
material defects using explicit scoring rules; and the Planner Agent
selects group--attribute supervision and configures each optimization
round using diagnostic evidence and fitting priors.
Emitter-Aware Physical Optimization (EAPO) further improves
material--lighting separation through source calibration and
scene-specific light transport under accumulated material constraints.

We evaluate GaIR-Agent on indoor and outdoor inverse-rendering
benchmarks against state-of-the-art Gaussian inverse-rendering baselines.
Experiments demonstrate strong material recovery and state-of-the-art
relighting performance, with reduced supervision-generation costs
relative to the corresponding non-agentic pipeline.
Our main contributions are:
\begin{itemize}
    \item We propose \textbf{GaIR-Agent}, the first agentic framework
    for Gaussian inverse rendering, integrating vision-language
    reasoning with physically based optimization through three
    collaborative agents for scene-level material and illumination
    recovery.

    \item We introduce \textbf{Emitter-Aware Physical Optimization
    (EAPO)}, which combines source calibration, scene-specific
    visibility-aware transport, and retained material constraints
    to improve material--lighting decomposition.

    \item We demonstrate state-of-the-art relighting against external
baselines on indoor and outdoor benchmarks, and substantially
reduce material-target generation time and overall runtime
relative to the corresponding non-agentic pipeline.
The recovered Gaussian scenes support material editing and
controllable relighting.
\end{itemize}

%% file: sec/2_related_works.tex
\section{Related Work}

\subsection{Generative 3D and Gaussian Worlds}

NeRF and 3DGS~\cite{nerf,gaussiansplatting}, together with diffusion
priors~\cite{ddpm,ldm}, have driven rapid progress in generative 3D.
Existing methods span optimization-based 3D
generation~\cite{dreamfusion,magic3d,dreamgaussian,gaussiandreamer},
multiview generation~\cite{zero123,mvdream,syncdreamer,wonder3d},
feed-forward reconstruction~\cite{pixelsplat,mvsplat,lgm}, and scene
and world generation~\cite{text2room,scenedreamer3d,citydreamer,wonderjourney,wonderworld,cat3d,generativegs,flashworld,marble}.
Generative priors further improve reconstruction
quality~\cite{reconfusion,difix3d}. However, these representations
primarily target visual appearance; physically based material editing
and relighting additionally require explicit material--illumination
decomposition.

\subsection{Optically Controllable Gaussian Scenes}

Prior work explores exposure-aware
reconstruction~\cite{hdrnerf,rawnerf,hdrgs,gausshdr,phyhdrgs} and
blur-aware rendering~\cite{deblurnerf,dpnerf,dofgs,cocogaussian}.
Inverse rendering methods recover geometry, materials, and
illumination~\cite{nerfactor,neilf,neilfpp,tensoir,invrender}, while
Gaussian-based approaches further improve material estimation,
visibility, and light transport~\cite{gaussianshader,Liang_2024_CVPR_GSIR,r3dg,svgir,irgs,gigs,ghpt}.
Additional observations and learned priors help alleviate decomposition
ambiguities~\cite{recap,Niu_2026_CVPR,irhgp}.
GaIR-Agent coordinates scene-aware light initialization, selective
group--attribute supervision, and iterative fitting through
evidence-guided agent reasoning, while emitter-aware physical
refinement improves material--illumination decomposition in
complex Gaussian scenes.

\begin{figure*}[t]
    \centering
    \includegraphics[width=\textwidth]{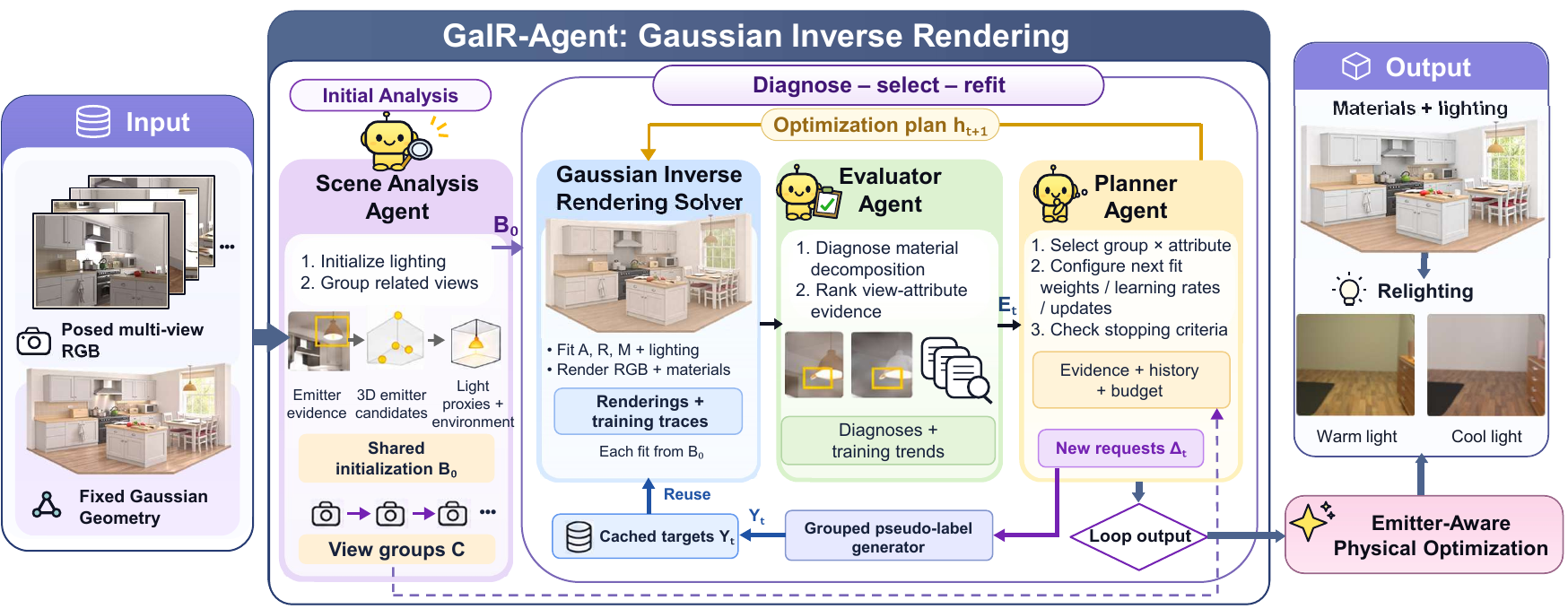}
    \caption{\textbf{GaIR-Agent framework.}
The Scene Analysis Agent establishes initialization $B_0$ and
related-view groups $\mathcal{C}$. The Evaluator diagnoses material
defects, and the Planner selects group--attribute supervision and
configures iterative refits. Generated targets accumulate in a reusable
cache; each refit starts from $B_0$ to control the starting point.
EAPO refines the final loop output for relighting.}
    \label{fig:overview}
\end{figure*}

\subsection{Agentic Generation and Visual Refinement}

Vision-language models and visual tools~\cite{clip,blip2,llava,visprog},
combined with iterative reasoning~\cite{react,selfrefine,reflexion},
have enabled agentic generation and
editing~\cite{idea2img,genartist,diffagent,t2icopilot}.
Quality evaluation and feedback-based
optimization~\cite{imagereward,geneval,ddpo} support visual refinement,
while recent agents extend these capabilities to 3D scene creation
and graphics control~\cite{blenderalchemy,sage,mllmsplat,liver}.
Unlike agents that generate or revise executable scene
programs~\cite{viga,thinkinginblender}, GaIR-Agent controls supervision
acquisition and continuous optimization within a physically based
Gaussian renderer to recover editable scene materials and illumination.

%% file: sec/3_method.tex
\section{Method}
\label{sec:method}

GaIR-Agent performs scene-level inverse rendering to recover editable
materials and illumination from posed RGB images
$\mathcal{D}=\{(I_i,C_i)\}_{i=1}^{N}$ and fixed Gaussian geometry
$\mathcal{X}$ (Fig.~\ref{fig:overview}). The Scene Analysis Agent
initializes illumination and groups views; the Evaluator Agent and
Planner Agent draw on accumulated optimization experience to adapt
material supervision and guide iterative fitting through physically
based rendering. EAPO refines the resulting materials and lighting
with source and transport models suited to indoor or outdoor
illumination, using refinement parameters specified by the Planner
Agent. We design distinct roles, evidence scopes, and structured
outputs for the three agents while using a shared VLM.

\subsection{Gaussian Inverse Renderer}
\label{sec:gaussian-solver}
Each Gaussian carries base color $A$ (termed albedo below), roughness
$R$, and metallicity $M$, with diffuse reflectance $k_d=(1-M)A$.
Fixed geometry supplies surface positions and normals for GGX
shading~\cite{Liang_2024_CVPR_GSIR}. We separate explicit sources
from environment illumination~\cite{Chen_2025_ICCV,Niu_2026_CVPR}.
Local sources use spatial proxies with spherical-Gaussian emission:
\begin{equation}
\begin{aligned}
S_k(\omega)&=\sum_l a_{kl}
 e^{\lambda_{kl}(\mu_{kl}^{\top}\omega-1)},\\
L_k(x)&=\frac{T(x,p_k)S_k(\omega_k)}
 {\max(\|p_k-x\|^2,\epsilon)}.
\end{aligned}
\label{eq:local-light}
\end{equation}
Here $a_{kl},\mu_{kl},\lambda_{kl}$ are RGB amplitude, unit axis,
and concentration; $p_k$ is the proxy position, $\omega_k$ its
incident direction, and $T$ traced transmittance. Local contributions
are normalized by proxy count. For outdoor illumination, we separate
concentrated sunlight from distributed sky radiance:
\begin{equation}
L_{\rm in}^{\rm out}(x,\omega)
=T_{\odot}(x,\omega)L_{\odot}(\omega)
+T_{\rm sky}(x,\omega)L_{\rm env}(\omega).
\label{eq:sun-sky}
\end{equation}
$L_{\odot}$ is parameterized by solar direction and power;
$L_{\rm env}$ represents the sky, and $T_{\odot},T_{\rm sky}$
describe geometric visibility. Environment shading uses a split-sum
approximation~\cite{Corona_2026_VISAPP}; EAPO refines its transport
treatment (Sec.~\ref{sec:emitter-aware-opt}).
At round $t$, the fitting objective for view $i$ is
\begin{equation}
\mathcal L_t(i)=\lambda_{\rm pbr}^{t}\mathcal L_{\rm pbr}(i)
+\sum_{q\in\{A,R,M\}}z_{iq}^{t}\lambda_q^{t}\ell_{iq}
+\mathcal R_{\rm light}.
\label{eq:solver}
\end{equation}
Here $z_{iq}^{t}$ activates available attribute supervision and
$\lambda_q^{t}$ controls its strength. $\mathcal L_{\rm pbr}(i)$
combines RGB $\ell_1$ and SSIM for view $i$, and $\ell_{iq}$ is
attribute $\ell_1$ over valid targets. We optimize this objective
across training views. Lighting regularization restricts
material--illumination compensation.

\subsection{Scene Analysis Agent}
\label{sec:scene-analysis}
Preset or random light initialization~\cite{Niu_2026_CVPR,Chen_2025_InvRGBLCode}
can place sources away from locations supported by the observations.
Our Scene Analysis Agent combines image semantics and multiview
geometry to establish an observation-driven initialization $B_0$
and related-view groups $\mathcal C$.
For local sources, SAM~2.1~\cite{Ravi_2025_SAM2} refines candidate
emitter regions. Backprojected samples are associated by spatial
proximity and normal compatibility; semantic review consolidates
repeated detections before allocating illumination proxies.
Proxy positions follow the supported surfaces, and linear RGB
observations initialize their emission.
For grouping, camera distance, orientation, and mutual visibility
define candidate paths subject to occlusion and motion constraints.
The agent reviews shared content, splits inconsistent paths, and
assigns each view to one ordered group. This grouping extends a
single-view diagnosis to related views and supports joint generation
of their requested material targets.

\subsection{Evaluator Agent}
\label{sec:evaluator-agent}
A low photometric error between PBR renderings and observed RGB
images does not ensure correct materials, since material and lighting
errors can compensate for each other. For each attribute, the
Evaluator randomly samples 20\% of previously unassessed training
views and compares the rendered attribute with same-view RGB,
excluding invalid regions. Its rules examine residual illumination,
color and detail errors in albedo; highlight inconsistencies in
roughness; and missed or spurious conductors in metallicity.
For applicable defect types $j$, the view--attribute score is
$s_{iq}^{t}=\sum_j c_{iqj}d_{iqj}$, where $c_{iqj}\in[1,10]$
rates observational support and $d_{iqj}\in[1,2]$ rates defect
extent and severity. Higher scores indicate stronger diagnostic
evidence of a defect. The Evaluator ranks views not yet supervised
for each attribute and identifies their related groups. Its
diagnoses, PBR metrics, and loss trends form evidence $\mathcal E_t$ for
the Planner.

\subsection{Planner Agent}
\label{sec:planner-agent}
\begin{figure}[t]
    \centering
    \includegraphics[width=\linewidth]{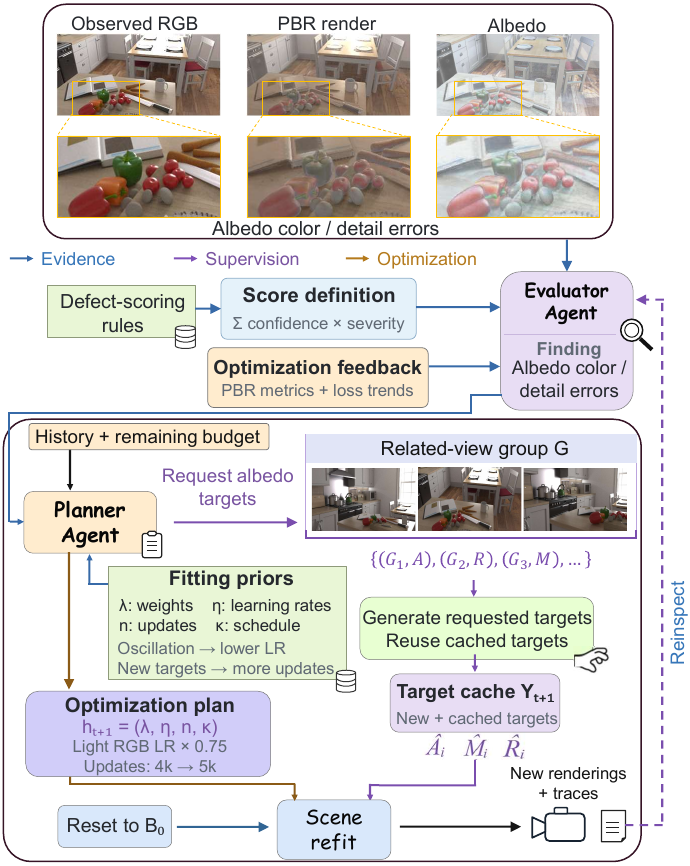}
    \caption{\textbf{Evidence-guided supervision and refitting.}
The Evaluator applies explicit scoring rules to diagnose the illustrated
albedo color and detail errors. The Planner integrates visual evidence,
optimization feedback, fitting priors, and decision history to select
group--attribute supervision and configure the next optimization round
within the remaining budget. Newly generated targets augment the cache,
and the scene is refitted from the common initialization $B_0$ using
accumulated supervision. New renderings and optimization traces drive
the next diagnosis--planning--refitting cycle.}
    \label{fig:agent-decision}
\end{figure}

An initial RGB fit from $B_0$ supplies the first diagnostic evidence.
Planner combines $\mathcal E_t$, active supervision $\mathcal S_t$,
decision history, and remaining budget to choose new group--attribute
requests $\Delta\mathcal S_t$ and a fitting configuration
$h_{t+1}=(\boldsymbol\lambda,\boldsymbol\eta,n,\kappa)$:
loss weights, learning rates, updates, and schedule
(Fig.~\ref{fig:agent-decision}). We provide Planner with optimization
priors that link observed fitting behavior to candidate interventions,
including reducing a recently increased supervision weight after PBR
degradation, lowering learning rates under oscillation, adding
supervision for persistent material defects, and extending fitting
when detail errors persist while the loss continues to decrease.
Planner combines these priors with visual evidence and optimization
history to determine the next intervention and its magnitude.

When a view is selected for attribute $q$, Planner requests $(G,q)$
for its group $G\in\mathcal C$, established by the Scene Analysis
Agent, extending supervision of $q$ to all views in that group.
The group-level generator~\cite{NVIDIA_2025_CosmosDiffusionRenderer,Liang_2025_CVPR}
jointly produces view-aligned targets in the established group order.
New targets $\Delta\mathcal Y_t$ augment the target cache
$\mathcal Y_t$; existing targets are reused without repeated generation.

Make $\Theta$ denote trainable material and illumination
parameters. Each revised plan is fitted from the common
initialization:
\begin{equation}
\mathcal Y_{t+1}=\mathcal Y_t\cup\Delta\mathcal Y_t,
\qquad
\Theta_{t+1}=\operatorname{Fit}(B_0,\mathcal Y_{t+1},h_{t+1}).
\label{eq:refit}
\end{equation}
Resetting trainable parameters and optimizer state controls the
starting point and limits carry-over from potentially biased
optimization trajectories. Supervision and decision history remain
available for cross-round comparison. Re-rendering supplies the next
decision cycle. Early termination requires the prescribed attribute
pass rates, cross-round PBR stability, and minimum final-round length.
Otherwise, the loop returns the last complete fit when its budget
is exhausted. The cumulative budget includes the initial RGB fit
and all agent-loop refits; EAPO is budgeted separately. We specify
the thresholds and step limits in Sec.~\ref{sec:experimental-setup}.
Held-out views affect neither decisions nor stopping.

\subsection{Emitter-Aware Physical Optimization}
\label{sec:emitter-aware-opt}
\begin{figure}[t]
\centering
\includegraphics[width=\columnwidth]{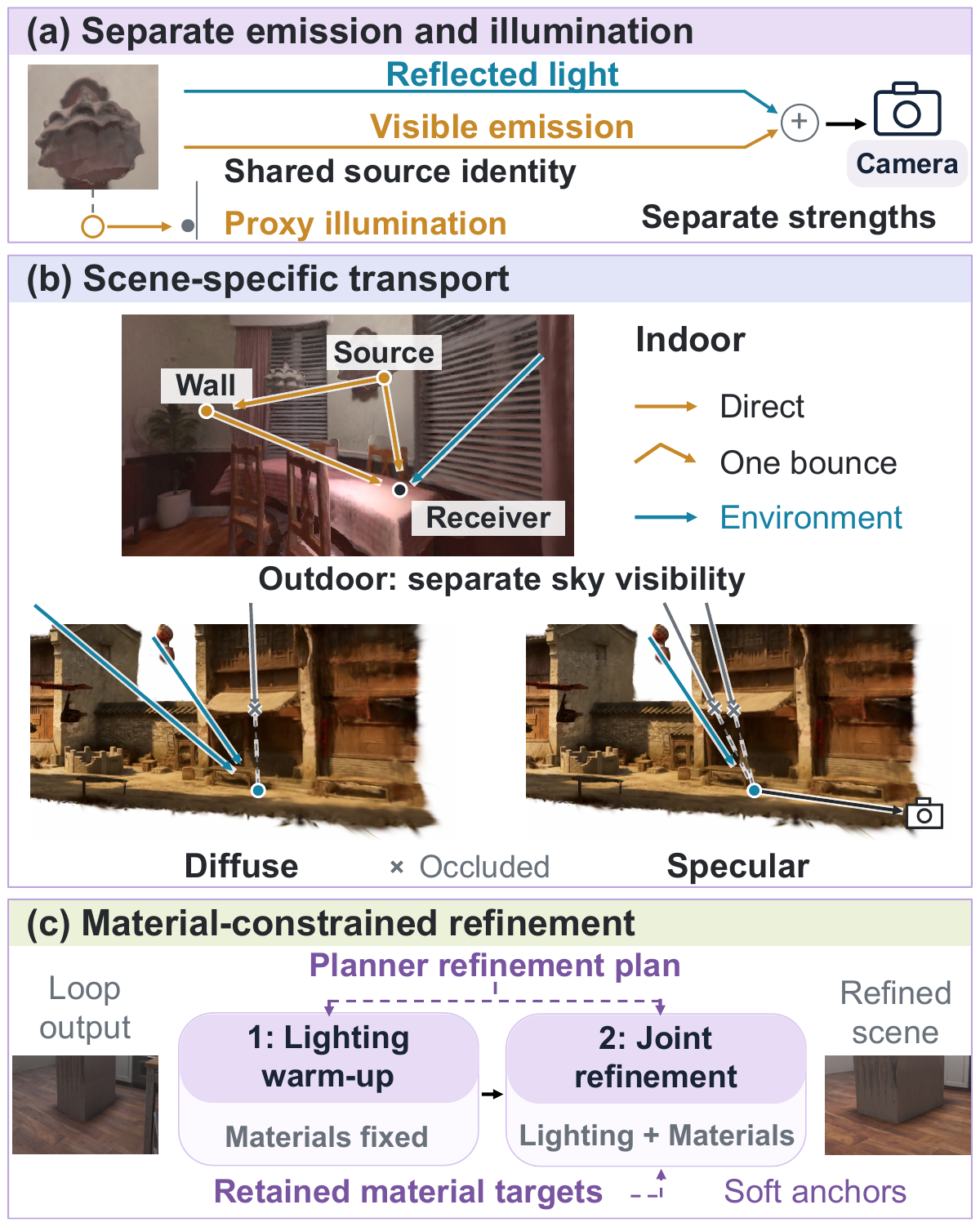}
\caption{\textbf{Emitter-Aware Physical Optimization (EAPO).}
(a) Indoor visible emission and proxy illumination share source identity
but have separate strengths.
(b) Schematic paths on rendered scenes illustrate one-bounce reflection
indoors and separate diffuse and specular sky visibility outdoors.
(c) A one-time plan from the Planner guides lighting warm-up with
materials fixed, followed by joint refinement with retained material
targets as soft constraints.}
\label{fig:eapo-mechanism}
\end{figure}

EAPO refines the loop output $(\Theta_T,\mathcal Y_T)$ to reduce
material compensation for source and transport errors
(Fig.~\ref{fig:eapo-mechanism}). Both scene types use explicit source
calibration, visibility-aware transport, and retained material priors.
The Scene Analysis Agent reviews surface and illumination evidence, Evaluator
summarizes training diagnostics, and Planner supplies a one-time plan
of learning rates, constraint weights, and update budgets within the
fixed physical model.

\paragraph{Source-aware image formation.}
Indoors, visible emission and incident proxy illumination share source
identity but have separate amplitudes. For emitter-group weights
$w_j\geq0$ with $\sum_jw_j\leq1$, we render
\begin{equation}
L_{\rm out}=gL_{\rm refl}+\sum_jw_jE_j,
\qquad
g=1-\sum_jw_j(1-\rho_j).
\label{eq:emitter-composite}
\end{equation}
Here $E_j$ is visible emission and $\rho_j\in(0,1]$ attenuates passive
reflection; ordinary surfaces have $g=1$. Geometry and multiview
surface-role evidence determine emitter membership. Proxy gains and
environment corrections calibrate incident light, reducing the need to
absorb source errors into material color. Outdoors, explicit sunlight
and a nonnegative smooth sky represent concentrated and distributed
illumination; solar direction, power, and sky radiance are calibrated.

\paragraph{Visibility-aware transport.}
Indoors, $N_\omega$ cosine-sampled hemisphere directions collect
secondary reflection or environment radiance:
\begin{equation}
\begin{aligned}
I_s&=\alpha_s L_{\mathrm{hit},s}^{\mathrm{refl}}
 +(1-\alpha_s)L'_{\mathrm{env}}(\omega_s),\\
L_{\mathrm{refl}}&=L'_{\mathrm{dir}}
 +\frac{\pi}{N_\omega}\sum_s f_r(\omega_s)\widetilde I_s.
\end{aligned}
\label{eq:sampled-transport}
\end{equation}
Here $\alpha_s$ is traced opacity, $L'_{\rm dir}$ is direct proxy
reflection, and $f_r$ is the receiver BRDF with its view direction
implicit. Sparse incident radiance is interpolated using surface
position and normal to obtain $\widetilde I_s$ before BRDF evaluation.
Primary and secondary shading share calibrated sources. The sampled
term replaces the initial split-sum environment term and adds one
surface-to-surface reflection. Emitter illumination enters through
proxies without adding visible emission again at secondary hits.
Outdoors, EAPO instead corrects directional sky occlusion:
\begin{equation}
L_{\rm sky}=V_d\odot L_d+V_s\odot L_s,
\qquad
V_s=\frac{\sum_k T_k W_k}{\sum_k W_k}.
\label{eq:sky-visibility}
\end{equation}
$L_d,L_s$ are the unoccluded diffuse and specular sky components;
$V_d$ is diffuse sky visibility. For GGX proposal directions $\omega_k$
with density $p_k$, $T_k$ is traced transmittance and
$W_k=f_{\rm spec}(\omega_k)L_{\rm env}(\omega_k)(n^\top\omega_k)_+/p_k$,
where $f_{\rm spec}$ is the specular BRDF and $n$ the surface normal.
The ratio is channelwise, with unit visibility for zero incident energy.
This preserves the prefiltered sky BRDF while accounting for the
different angular support of glossy reflection. The outdoor branch
does not add the indoor one-bounce term.

\paragraph{Anchored physical refinement.}
EAPO first fits illumination and indoor emitter terms with $A/R/M$
fixed, then jointly refines lighting and supported material attributes
on fixed geometry:
\begin{equation}
\mathcal L_{\rm EAPO}=\ell_{\rm rgb}^{\rm sat}
+\sum_{q\in\mathcal Q}\beta_q\ell_q^{\rm anchor}
+\gamma_r\mathcal R_r+\mathcal R_{\rm illum}.
\label{eq:physical-objective}
\end{equation}
The RGB loss combines SSIM with an $\ell_1$ term that treats saturated
observations as lower bounds. Soft anchors retain available material
targets on valid regions while permitting correction; indoor anchors
exclude emissive surfaces. $\mathcal Q=\{A,R\}$ indoors, with $M$ fixed, and
$\mathcal Q=\{A,R,M\}$ outdoors. $\mathcal R_r$ smooths roughness across
supported surface neighborhoods; outdoor weights use geometry and
detached metallicity rather than diffuse texture. Illumination penalties
constrain source-gain drift indoors and sun--sky deviations outdoors,
including observed sky RGB where available. Relighting
replaces the recovered illumination; indoor visible emission is
disabled while materials and passive reflection are retained.

%% file: sec/4_experiments.tex
\section{Experiments}
\label{sec:experiments}

We evaluate material recovery and relighting, the cost of acquiring
supervision and fitting scenes, and the gains from EAPO.

\subsection{Experimental Setup}
\label{sec:experimental-setup}

\paragraph{Benchmarks and geometry.}
We use Kitchen, Bathroom, Bedroom, and Living Room from
FIPT-Synthetic~\cite{Wu_2023_ICCV}, with LDR observations released
by IRIS~\cite{Lin_2025_CVPR}. They contain 202/109/208/213 training
views and 15/13/14/14 evaluation views per task, respectively,
at $640\times320$.
NeuSky Synthetic v1.0~\cite{Gardner_2026_NeuSkySynthetic,gardner2024sky}
provides five outdoor scenes, each with 250 training, 25 validation,
and 25 test views at $1920\times1080$; relighting uses the prescribed
test HDRIs and rotations. We prepare a common Gaussian geometry
for each scene: the indoor fit is initialized from the reference mesh,
while the outdoor fit is initialized from the released point cloud
and optimized against training observations with normal priors.
This geometry is then frozen and shared across inverse-rendering
configurations to control the geometric input. IRGS and LumiGauss
convert it to their native 2D Gaussians; the other methods retain
3D Gaussians.

\paragraph{Baselines and supervision.}
Indoor baselines are GS-IR~\cite{Liang_2024_CVPR_GSIR},
GI-GS~\cite{gigs}, IRGS~\cite{irgs}, and
SGS-Intrinsic~\cite{Niu_2026_CVPR};
outdoor baselines are GS-IR, LumiGauss~\cite{Kaleta_2025_WACV},
R3GW~\cite{Corona_2026_VISAPP}, and InvRGB+L~\cite{Chen_2025_ICCV}.
All external material targets come from the 7B inverse model of
Cosmos-Transfer1-DiffusionRenderer~\cite{Liang_2025_CVPR,NVIDIA_2025_CosmosDiffusionRenderer}.
SGS-Intrinsic uses dense $A/R$ targets and fixed Cosmos metallicity,
retaining its internal RGB$\leftrightarrow$X branch. Our RGB-only
InvRGB+L adaptation uses dense $A/R$ targets, zero metallicity, and
no LiDAR. The remaining external baselines use no external material
targets. Here, $A/R/M$ denote base color, roughness, and metallicity.
All configurations use the shared source geometry and the evaluation
protocol below.

\paragraph{Configurations.}
GaIR-Agent builds on a Gaussian inverse-rendering pipeline with
Cosmos material supervision. The non-agentic configuration serves
as our internal reference. It uses all-view $A/R/M$ targets generated
one view at a time, brightness- and geometry-based light
initialization, and a fixed fitting schedule. Both configurations
share the base solver, source geometry, and Cosmos generator.
For each scene, the final agent-loop fit plus EAPO matches the
update count of the non-agentic pipeline.

The comparison with the non-agentic pipeline evaluates the
complete workflow. The paired EAPO ablations control for
additional optimization through separate time- and step-matched
continuations.

Each agent-loop refit resets trainable parameters and optimizer
state to $B_0$ for a common starting point. Material targets and
decision history carry over. Held-out images guide neither decisions
nor stopping. We serve Qwen3.8-27B~\cite{QwenTeam_2026_Qwen38}
through vLLM~\cite{Kwon_2023_vLLM} and run all experiments on a
single NVIDIA A800 GPU.

\begin{table}[t]
\centering
\caption{Material decomposition and relighting on FIPT-Synthetic
under shared source geometry.}
\label{tab:main_indoor}
\footnotesize
\setlength{\tabcolsep}{1.3pt}
\renewcommand{\arraystretch}{1.10}
\begin{tabular*}{\columnwidth}
{@{\extracolsep{\fill}}lcc@{\hspace{4pt}}cccc@{}}
\toprule
& \multicolumn{2}{c}{Material}
& \multicolumn{4}{c}{Relighting}\\
\cmidrule(lr){2-3}\cmidrule(l){4-7}
Method
& \shortstack{$k_d$\\PSNR$\uparrow$}
& \shortstack{Roughness\\PSNR$\uparrow$}
& PSNR$\uparrow$ & SSIM$\uparrow$
& LPIPS$\downarrow$ & MAE$\downarrow$\\
\midrule
GS-IR~\cite{Liang_2024_CVPR_GSIR}
&12.14&12.81&17.59&0.7016&0.3038&0.1278\\
GI-GS~\cite{gigs}
&10.28&12.76&15.35&0.6390&0.3304&0.1642\\
IRGS~\cite{irgs}
&11.55&8.470&15.59&0.6508&0.3880&0.1643\\
SGS-Intrinsic~\cite{Niu_2026_CVPR}
&22.16&23.95&19.64&0.7752&0.2765&0.0916\\
\midrule
\shortstack[l]{Non-agentic\\pipeline}
&\textbf{28.35}&\textbf{30.56}
&\underline{21.65}&\textbf{0.8116}
&\underline{0.2124}&\underline{0.0724}\\
Ours
&\underline{23.99}&\underline{26.91}
&\textbf{22.38}&\underline{0.8021}
&\textbf{0.2071}&\textbf{0.0720}\\
\bottomrule
\end{tabular*}
\vspace{2pt}
\parbox{\columnwidth}{\footnotesize
Bold/underline mark the best/second-best scores.}
\end{table}

\begin{table}[t]
\centering
\caption{Material decomposition and relighting on NeuSky Synthetic
under shared source geometry.}
\label{tab:main_outdoor}
\footnotesize
\setlength{\tabcolsep}{1.3pt}
\renewcommand{\arraystretch}{1.10}
\begin{tabular*}{\columnwidth}
{@{\extracolsep{\fill}}lcc@{\hspace{4pt}}cccc@{}}
\toprule
& \multicolumn{2}{c}{Material}
& \multicolumn{4}{c}{Relighting}\\
\cmidrule(lr){2-3}\cmidrule(l){4-7}
Method
& \shortstack{$k_d$\\PSNR$\uparrow$}
& \shortstack{Roughness\\PSNR$\uparrow$}
& PSNR$\uparrow$ & SSIM$\uparrow$
& LPIPS$\downarrow$ & MAE$\downarrow$\\
\midrule
GS-IR~\cite{Liang_2024_CVPR_GSIR}
&15.64&7.225&17.05&0.4212&0.4866&0.2640\\
LumiGauss~\cite{Kaleta_2025_WACV}
&16.62&--&17.33&0.4310&0.4208&0.2480\\
R3GW~\cite{Corona_2026_VISAPP}
&18.30&9.333&\underline{18.34}
&0.5656&0.4670&0.2140\\
InvRGB+L~\cite{Chen_2025_ICCV}
&\underline{20.13}&\underline{12.43}
&17.58&0.6193&0.4447&0.1194\\
\midrule
\shortstack[l]{Non-agentic\\pipeline}
&\textbf{20.70}&12.32&17.81
&\underline{0.6423}&\underline{0.4145}&\underline{0.1079}\\
Ours
&19.22&\textbf{12.85}&\textbf{18.40}
&\textbf{0.6578}&\textbf{0.3860}&\textbf{0.1016}\\
\bottomrule
\end{tabular*}
\vspace{2pt}
\parbox{\columnwidth}{\footnotesize
Bold/underline mark the best/second-best scores;
-- denotes an unsupported output.}
\end{table}

\begin{figure*}[t]
\centering
\includegraphics[width=\textwidth,pagebox=cropbox]{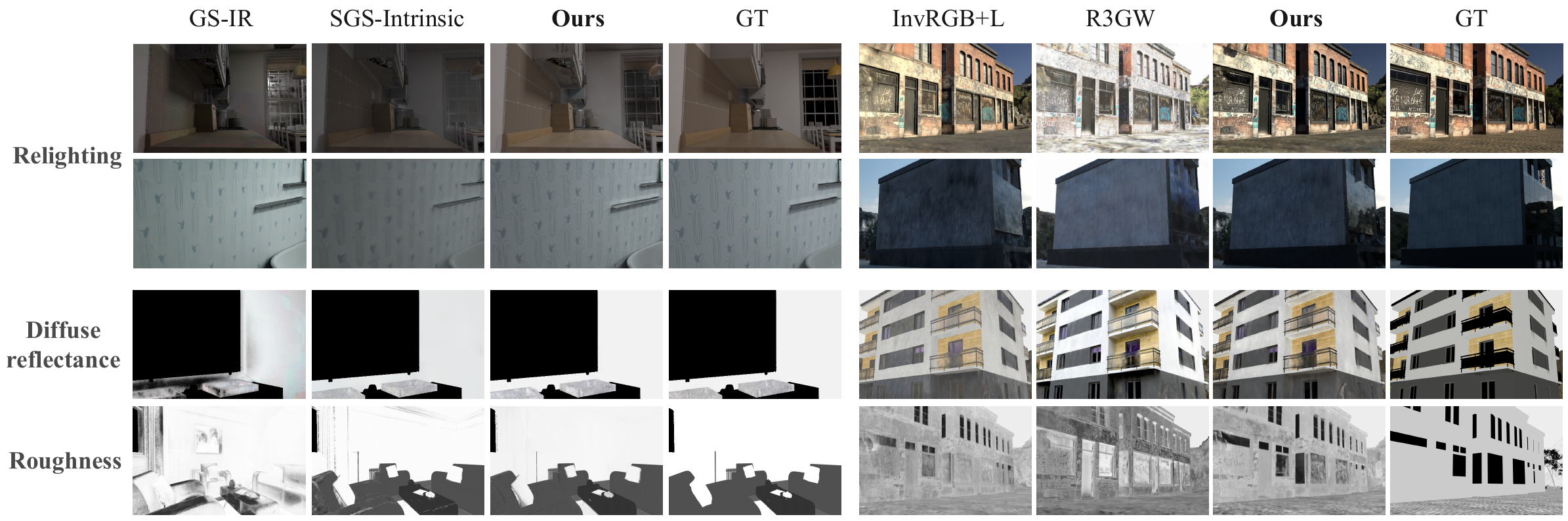}
\caption{\textbf{Qualitative comparison on FIPT-Synthetic (left) and
NeuSky Synthetic (right).}
The top two rows show relighting, followed by diffuse reflectance
and roughness. GT denotes ground truth.}
\label{fig:qualitative-comparison}
\end{figure*}

\paragraph{Agent-loop settings.}
Both benchmarks use a cumulative budget of 15,000 optimization
steps per scene, including the initial RGB fit and all agent-loop
refits but excluding EAPO. Each round uses at most 10,000 steps,
and the final loop round uses at least 5,000 steps. Runs completed
2--3 rounds, using approximately 13,000 steps per scene indoors
and 14,000 outdoors.

For base color, roughness, and metallicity, a sampled view passes
when its total defect score is strictly below 14, 14, and 12,
respectively. Early termination requires at least 80\% of the
samples assessed in the current round to pass for each attribute.
It also requires stable PBR reconstruction between consecutive
rounds: the mean metrics over all training views must change
by no more than 2\% in relative magnitude for MAE, 0.004 in
absolute value for SSIM, and 0.15~dB in absolute value for PSNR.

\paragraph{Metrics.}
We report PSNR for diffuse reflectance $k_d=(1-M)A$ and roughness,
and relighting PSNR, SSIM~\cite{Wang_2004_SSIM}, AlexNet
LPIPS~\cite{Zhang_2018_CVPR}, and RGB MAE. Indoor material scoring
follows the shared IRIS protocol: 8-bit floor quantization, roughness
clamped to $[0.2,1]$, emissive pixels zeroed, and full-image MSE
normalization; $k_d$ additionally uses pixels whose quantized
reference roughness equals one. Indoor relighting uses the prescribed
replacement lights and 64 samples per pixel, retaining native
visibility models.
Outdoors, $k_d$ PSNR uses scalar scale alignment on foreground,
and roughness PSNR uses foreground pixels. Relighting PSNR uses
scalar exposure alignment on foreground; SSIM and MAE use unaligned
full images; LPIPS uses foreground images with a common 0.5
background. Base color is converted to $k_d$ using predicted
metallicity where necessary. All methods use these scoring rules;
we average views within each scene and then weight scenes equally.

\begin{figure}[t]
\centering
\includegraphics[width=\linewidth,pagebox=cropbox]{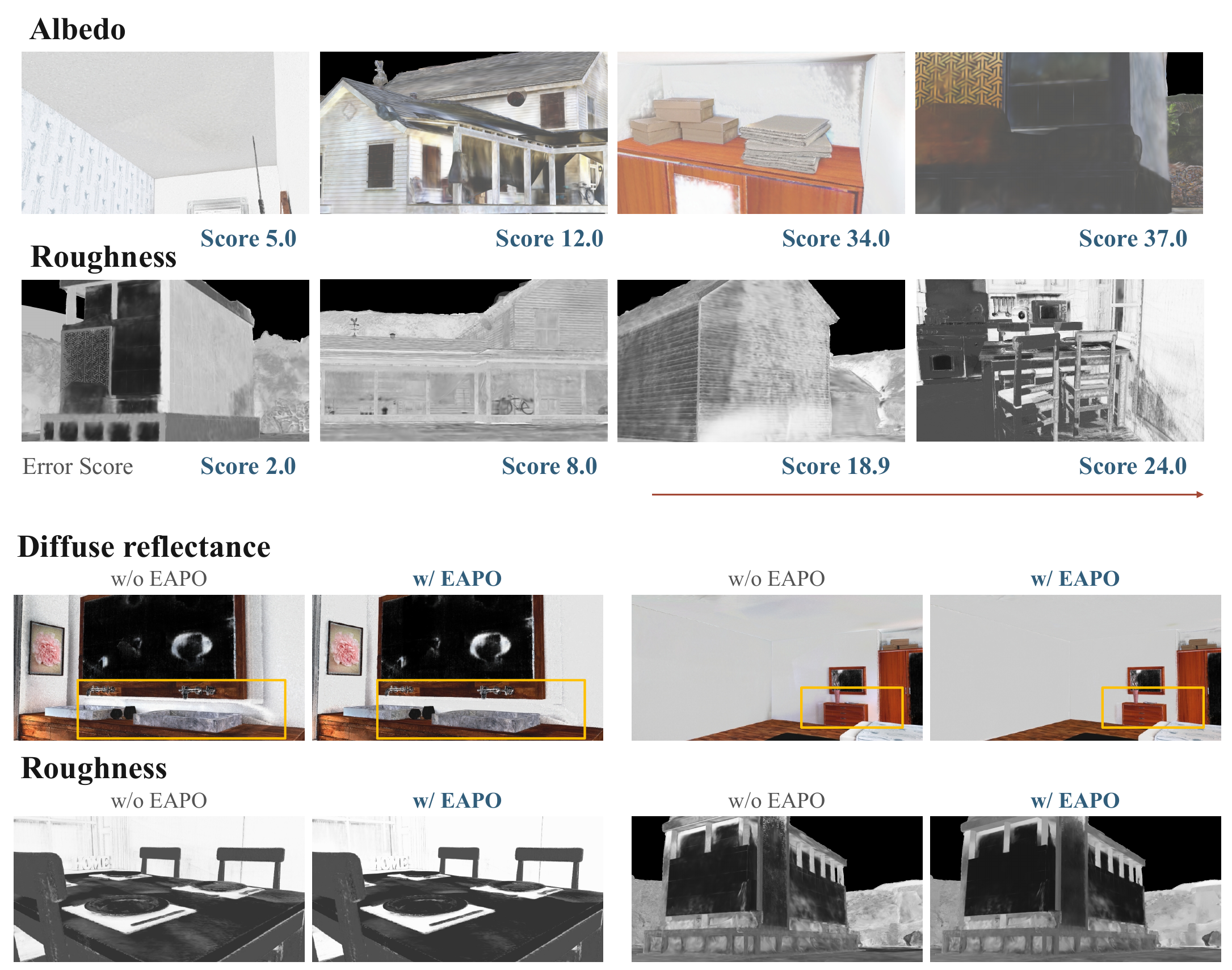}
\caption{\textbf{Evaluator diagnostics and qualitative EAPO ablation.}
Top: albedo and roughness examples ordered by increasing rule-based
error score within each row. Bottom: paired material maps before
and after EAPO, showing indoor diffuse reflectance and indoor/outdoor
roughness. Yellow boxes highlight diffuse-reflectance differences.}
\label{fig:eapo-evaluator-qualitative}
\end{figure}

\subsection{Material Recovery and Relighting}
\label{sec:quality-results}

\paragraph{Quantitative comparison.}
Against the external baselines, GaIR-Agent achieves state-of-the-art
relighting on both benchmarks. It leads on all six indoor metrics
(Table~\ref{tab:main_indoor}) and on outdoor roughness PSNR
and all four relighting metrics (Table~\ref{tab:main_outdoor}).
On their respective benchmarks, Cosmos-supervised SGS-Intrinsic
and InvRGB+L attain higher material PSNRs than baselines without
external targets, motivating our analysis of supervision costs.

The non-agentic pipeline with all-view supervision outperforms
every external baseline on all six indoor metrics. GaIR-Agent
improves relighting PSNR over this internal reference by
0.73~dB indoors and 0.59~dB outdoors, with lower LPIPS and MAE on
both benchmarks. Indoors, it uses 948 of 2,196 view--attribute
targets (56.8\% fewer).

\paragraph{Qualitative comparison.}
In Fig.~\ref{fig:qualitative-comparison}, GaIR-Agent better matches
the ground-truth lighting contrast in the kitchen and preserves
the bathroom wall pattern. Outdoor relighting more closely matches
the ground-truth facade brightness and contrast. The material maps
also show clearer indoor surface boundaries and reduced appearance
variation in outdoor roughness.

\subsection{Acquisition and Optimization Efficiency}
\label{sec:efficiency-results}

\paragraph{Measurement.}
Table~\ref{tab:efficiency} reports mean per-scene times from the
quality runs of configurations using Cosmos targets. Cosmos sums
the measured duration of all generation calls, including supplemental
calls during the agent loop. Train includes all numerical fitting
and EAPO. Agent measures agent inference. We define overall runtime
as the sum of these measured stage times.
Cosmos uses 57-frame clips and 15 steps at $1280\times704$.
Each clip repeats one image or an ordered view group, with one
aligned target retained per original view. Indoor SGS-Intrinsic
and the non-agentic pipeline share the same $A/R/M$ target set.

\paragraph{Acquisition and light initialization.}
The Scene Analysis Agent forms ordered view groups from camera
geometry and shared semantic content. Across rounds, the Planner
uses the Evaluator's diagnoses to request additional attributes
for selected groups. Cosmos jointly generates aligned targets for
all views in each request, and GaIR-Agent caches them for later refits.
GaIR-Agent reduces Cosmos time by 85.6\% indoors and 90.2\%
outdoors relative to the non-agentic pipeline.

Indoors, scene analysis cuts the number of local light proxies
from 131 to 31 across four scenes, reducing the number of visibility
and shading evaluations. With all refits and EAPO included,
Train decreases from 4.35 to 4.12~h (5.3\%).
Outdoors, training takes 8.04~h versus 4.98~h, with repeated refits
and EAPO's scene-specific sky visibility treatment.
The savings in target generation reduce overall runtime
from 13.86 to 6.96~h indoors (49.8\%) and from 20.86 to 11.61~h
outdoors (44.3\%).

\begin{table}[t]
\centering
\caption{Measured per-scene costs (hours) of configurations using
Cosmos material supervision on a single NVIDIA A800.}
\label{tab:efficiency}
\footnotesize
\setlength{\tabcolsep}{2pt}
\renewcommand{\arraystretch}{1.08}
\begin{tabular*}{\columnwidth}{@{\extracolsep{\fill}}lrrr@{}}
\toprule
Method & Cosmos & Train & Agent\\
\midrule
\multicolumn{4}{l}{\textbf{(a) FIPT-Synthetic}}\\
SGS-Intrinsic~\cite{Niu_2026_CVPR} &9.51&2.63&--\\
Non-agentic pipeline &9.51&4.35&--\\
Ours &1.37&4.12&1.47\\
\midrule
\multicolumn{4}{l}{\textbf{(b) NeuSky Synthetic}}\\
InvRGB+L~\cite{Chen_2025_ICCV} &10.57&2.14&--\\
Non-agentic pipeline &15.88&4.98&--\\
Ours &1.56&8.04&2.01\\
\bottomrule
\end{tabular*}
\vspace{2pt}
\parbox{\columnwidth}{\footnotesize
Scene averages. Cosmos: material-target generation;
Train: numerical optimization, including all refits and EAPO for Ours;
Agent: agent inference. -- denotes an unused component.}
\end{table}

\subsection{EAPO Ablation and Evaluator Diagnostics}
\label{sec:eapo-diagnostics}

\paragraph{Controlled physical refinement.}
All variants in Table~\ref{tab:eapo_ablation} start from the same
final agent-loop checkpoint for each scene, with geometry,
training views, and material targets fixed. Ours w/o EAPO evaluates
this checkpoint directly. The two controls continue fitting with the
original solver, matching either EAPO's optimization time or its
update count.

On both benchmarks, EAPO outperforms both matched continuations
on all four metrics. Its relighting PSNR exceeds either control
by at least 1.36~dB indoors and 0.42~dB outdoors, supporting
gains beyond additional fitting. Relative to the loop output,
EAPO improves both material PSNRs and raises relighting PSNR
by 1.48~dB indoors and 0.68~dB outdoors. The bottom panels of
Fig.~\ref{fig:eapo-evaluator-qualitative} show paired changes
in indoor diffuse reflectance and reduced roughness variation
on the kitchen tabletop and outdoor facade.

\begin{table}[t]
\centering
\caption{EAPO ablation with identical per-scene starting checkpoints,
geometry, and material targets.}
\label{tab:eapo_ablation}
\footnotesize
\setlength{\tabcolsep}{2pt}
\renewcommand{\arraystretch}{1.08}
\begin{tabular*}{\columnwidth}{@{\extracolsep{\fill}}lcccc@{}}
\toprule
& \multicolumn{2}{c}{Material}
& \multicolumn{2}{c}{Relighting}\\
\cmidrule(lr){2-3}\cmidrule(l){4-5}
Configuration & \shortstack{$k_d$\\PSNR$\uparrow$}
& \shortstack{Roughness\\PSNR$\uparrow$}
& PSNR$\uparrow$ & LPIPS$\downarrow$\\
\midrule
\multicolumn{5}{l}{\textbf{(a) FIPT-Synthetic}}\\
Ours w/o EAPO &21.77&25.23&20.90&0.2274\\
Refit (time-matched) &21.87&26.27&21.01&0.2253\\
Refit (step-matched) &21.87&26.34&21.02&0.2251\\
Ours &\textbf{23.99}&\textbf{26.91}&\textbf{22.38}&\textbf{0.2071}\\
\midrule
\multicolumn{5}{l}{\textbf{(b) NeuSky Synthetic}}\\
Ours w/o EAPO &18.83&12.49&17.72&0.4161\\
Refit (time-matched) &18.90&12.54&17.98&0.3987\\
Refit (step-matched) &18.83&12.54&17.89&0.3972\\
Ours &\textbf{19.22}&\textbf{12.85}&\textbf{18.40}&\textbf{0.3860}\\
\bottomrule
\end{tabular*}
\vspace{2pt}
\parbox{\columnwidth}{\footnotesize
Time-/step-matched refits match EAPO's optimization-time/update budget,
respectively. Bold marks the best score within each benchmark.}
\end{table}

\paragraph{Qualitative score interpretation.}
The top panels of Fig.~\ref{fig:eapo-evaluator-qualitative}
illustrate how higher scores track more visible albedo and roughness
defects. These scores help the Planner prioritize group--attribute
requests.

%% file: sec/5_conclusion.tex
\section{Conclusion}
\label{sec:conclusion}

We presented GaIR-Agent, the first agentic framework for Gaussian
inverse rendering. By coupling visual reasoning with physically
based optimization, our framework adapts supervision and fitting
to scene evidence for scene-level material--lighting decomposition.
Experiments across indoor and outdoor benchmarks demonstrate strong
relighting quality with substantially reduced supervision acquisition
costs relative to the non-agentic pipeline. These results highlight
the potential of agent-guided inverse rendering for equipping Gaussian
3D worlds with editable materials and controllable illumination.

%% file: sec/X_suppl.tex
\clearpage
\renewcommand{\thepage}{\arabic{page}}
\setcounter{section}{0}
\renewcommand{\thesection}{\Alph{section}}
\setcounter{table}{4}
\renewcommand{\thetable}{\arabic{table}}
\setcounter{figure}{6}
\renewcommand{\thefigure}{\arabic{figure}}
\providecommand{\theHsection}{}
\providecommand{\theHtable}{}
\providecommand{\theHfigure}{}
\renewcommand{\theHsection}{supp.\arabic{section}}
\renewcommand{\theHtable}{supp.\arabic{table}}
\renewcommand{\theHfigure}{supp.\arabic{figure}}
\maketitlesupplementary
\ifdefined\linenumbers
  \ifnum\value{linenumber}<2\relax
    \setcounter{linenumber}{932}%
  \fi
\fi
\raggedbottom
\setcounter{dbltopnumber}{4}
\renewcommand{\dbltopfraction}{0.95}
\renewcommand{\textfraction}{0.05}
\makeatletter
\setlength{\@fptop}{0pt}
\setlength{\@dblfptop}{0pt}
\makeatother

\newtcolorbox{GaIRPromptBody}[1][]{enhanced standard,breakable,sharp corners,
 colback=white,colframe=black,fontupper=\rmfamily\mdseries\upshape\normalsize,
 width=\linewidth,boxrule=0.45pt,boxsep=0pt,
 frame hidden,toprule at break=0.45pt,bottomrule at break=0.45pt,
 overlay={\draw[black,line width=0.5pt]
   ([xshift=0.35pt,yshift=0.35pt]frame.south west)
   rectangle ([xshift=-0.35pt,yshift=-0.35pt]frame.north east);},
 left=7pt,right=7pt,top=6pt,bottom=6pt,
 before skip=0pt,after skip=8pt,lines before break=3,
 pad at break*=6pt,
 before upper={\setlength{\parindent}{0pt}\setlength{\parskip}{3pt}},#1}
\newenvironment{GaIRPrompt}[2][]{%
 \par
 \ifdim\dimexpr\pagegoal-\pagetotal\relax<7\baselineskip
   \newpage
 \fi
 \addvspace{8pt}%
 \noindent{\rmfamily\normalsize\itshape #2}\par\nobreak\vspace{4pt}%
 \begin{GaIRPromptBody}[#1]%
}{\end{GaIRPromptBody}}
\newenvironment{GaIRCase}{%
 \par\smallskip\begingroup
 \setlength{\parindent}{0pt}\setlength{\parskip}{1pt}%
 \rmfamily\mdseries\itshape\normalsize\raggedright
}{\par\endgroup\smallskip}
\newcommand{\GaIRCaseHeading}[1]{%
 \par\addvspace{3pt}\noindent{\mdseries\itshape #1}\par\nobreak}
\newcommand{\GaIRCaseField}[2]{%
 \noindent\hangindent=1em\hangafter=1\mbox{\textit{#1}:}\ #2\par}
\newcommand{\GaIRPromptHeading}[1]{\par\smallskip\noindent{[#1]}\par\nobreak}
\newcommand{\GaIRPromptKey}[1]{\textnormal{\detokenize{#1}}}
\newenvironment{GaIRPromptItems}{\begin{itemize}[leftmargin=1.25em,itemsep=1pt,topsep=2pt]}{\end{itemize}}
\newenvironment{GaIRPromptSteps}{\begin{enumerate}[leftmargin=1.5em,itemsep=1pt,topsep=2pt]}{\end{enumerate}}
\setlength{\emergencystretch}{2em}

\section{Additional Implementation Details}\label{sec:supp_a}

\paragraph{Material-target acquisition.}
Cosmos uses 57-frame clips, 15 diffusion steps, and a resolution of
$1280\times704$. The non-agentic pipeline repeats a single input image
to form each clip and generates targets one view at a time.
GaIR-Agent repeats an ordered group of semantically related views
within each clip to generate their targets jointly. Both retain one
aligned target per original view for the requested attribute.
A \emph{target map} is one material attribute for one view, whereas
a \emph{generation call} processes one requested attribute for the clip.
This distinction allows a grouped call to supply multiple target maps.
Previously generated group--attribute targets are reused from the cache.

\paragraph{Accounting for the main-table runs.}
For the GaIR-Agent runs evaluated in main Tables~1 and~2, Train in
main Table~3 records the measured numerical optimization time for
inverse rendering. It covers the initial RGB fit, all subsequent
inverse-rendering refits of materials and lighting, and EAPO.
Before EAPO, these runs use approximately 13,000 updates per scene
\emph{on average} over the four indoor scenes and 14,000 over the
five outdoor scenes. These averages include the initial fit and all
agent-loop refits; an update is one numerical optimizer step.
The Cosmos column includes the measured duration of every additional
target-generation call across all loop rounds.

\paragraph{Numerical evaluation conventions.}
Indoor material evaluation uses 8-bit floor quantization, roughness
clamping to $[0.2,1]$, zeroed emissive pixels, and full-image MSE
normalization. Diffuse-reflectance evaluation additionally selects
pixels whose quantized reference roughness equals one. Outdoor
diffuse-reflectance PSNR and relighting PSNR use foreground scalar
scale and exposure alignment, respectively. Roughness uses foreground
pixels; SSIM and MAE use unaligned full images; LPIPS uses foreground
images with a common 0.5 background. Supplementary measurements follow
these evaluation conventions from the main paper. Per-scene results are identified by scene
name; benchmark means weight scenes equally.

\section{Additional Results and Agent Execution}\label{sec:supp_b}
The main experiments establish relighting quality and complete-workflow
efficiency. Here we examine the generation-cost contribution of semantic
grouping, explain how accumulated evidence guides EAPO, demonstrate
illumination editing in recovered Gaussian worlds, and trace an
actual Kitchen execution.

\begin{figure*}[t]
\centering
\includegraphics[width=\textwidth]{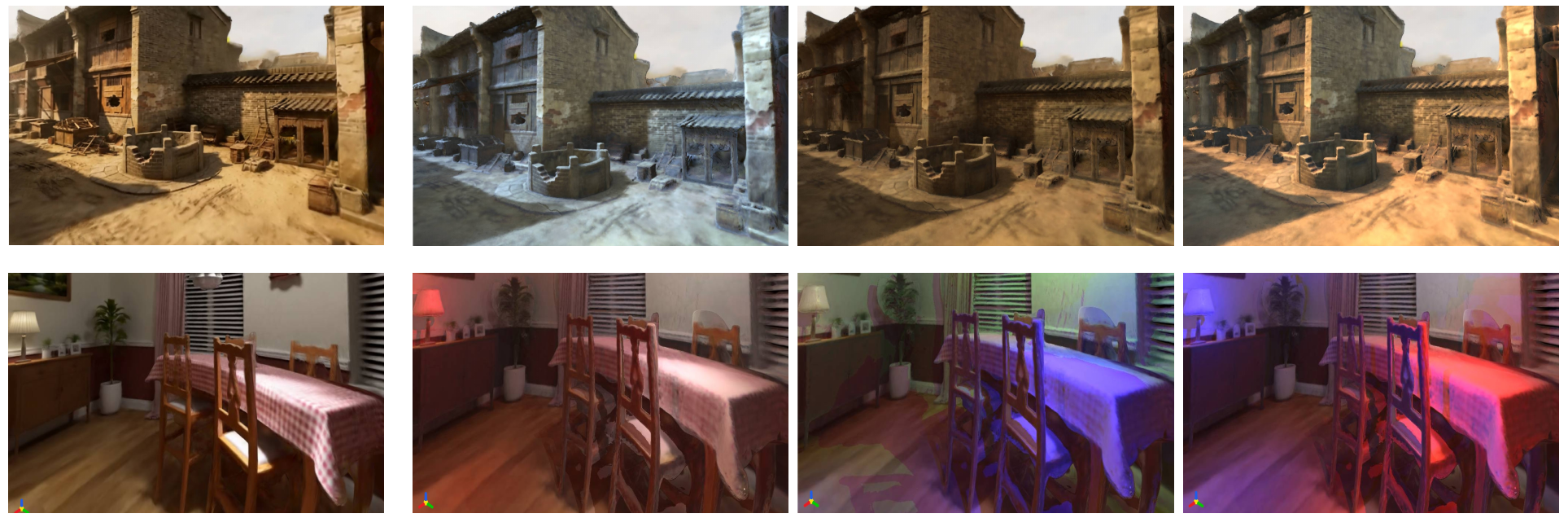}
\caption{Controllable relighting of recovered Gaussian worlds. Each row shows one scene under different illumination settings: separate sunlight and environment controls outdoors (top), and local-source color and intensity controls indoors (bottom). Lighting edits retain the recovered geometry and materials.}
\label{fig:supp-controllable}
\end{figure*}

\subsection{Cost of semantic-group generation}
We use Kitchen and Glass Building as concrete indoor and outdoor
examples to make the generation-cost effect of semantic grouping
explicit. Identical requested view--attribute sets are generated
individually or in the established semantic groups, using the same
generator, resolution, diffusion steps, and map count. Selected sets
contain 60 maps per scene.

Grouping saves 70.5\% and 65.1\% for the selected Kitchen and
Glass Building sets, and 64.9\% for all 750 Glass Building maps
(Table~\ref{tab:supp_acquisition}). These fixed-set $A/R/M$ measurements
exclude normal generation. Main Table~3 averages complete runs over
four indoor or five outdoor scenes, including every loop round.
The present comparison isolates grouping at a fixed target count.
In the full workflow, the Planner also selects which group--attribute
targets to acquire and reuses cached targets. Grouping reduces calls
for the chosen targets, while selection determines the supervision
set; these mechanisms together account for the acquisition strategy
evaluated in main Table~3. GaIR-Agent substantially reduces supervision acquisition cost and overall runtime while maintaining competitive material recovery and improving relighting PSNR (main Tables 1–3).

\begin{table}[t]
\centering
\caption{Measured generation time (hours) for identical requested target sets.}
\label{tab:supp_acquisition}
\footnotesize
\setlength{\tabcolsep}{6pt}\renewcommand{\arraystretch}{1.04}
\begin{tabular}{@{}lrrrr@{}}
\toprule
Set & Maps & Calls & Single & Grouped\\
\midrule
\multicolumn{5}{l}{\textbf{Kitchen}}\\
Selected & 60 & 60/15 & 1.354 & \textbf{0.400}\\
\midrule
\multicolumn{5}{l}{\textbf{Glass Building}}\\
Full & 750 & 750/189 & 14.674 & \textbf{5.151}\\
Selected & 60 & 60/15 & 1.165 & \textbf{0.407}\\
\bottomrule
\end{tabular}
\vspace{2pt}
\parbox{\columnwidth}{\footnotesize Calls: single-view/grouped. Selected denotes 60 target maps in one acquisition.}
\end{table}

\subsection{Agent-planned physical optimization}
EAPO is the final, agent-planned physical-optimization stage of
GaIR-Agent. It takes the recovered scene and accumulated material
targets from the agent loop. The Scene Analysis Agent reviews surface
and illumination evidence, and the Evaluator Agent summarizes training
diagnostics. Using this evidence and fitting priors, the Planner Agent
specifies learning rates, material-constraint weights, warm-up length,
and update budget within the fixed physical model. Numerical
optimization executes this one-time plan: illumination is calibrated
with materials fixed, followed by joint material--lighting refinement.
The retained target cache supplies material constraints, and the
final diagnoses and fitting history inform their weights, learning
rates, and optimization duration. EAPO therefore continues the
evidence-guided workflow in the physical optimizer, connecting
scene-level reasoning to numerical material--lighting refinement.
Main Table~4 evaluates this refinement from the shared loop output
against ordinary continuations matched in time or update count.

\subsection{Controllable illumination in Gaussian worlds}
\label{sec:supp-controllable}
Figure~\ref{fig:supp-controllable} complements the main-paper teaser
with further illumination edits of recovered Gaussian scenes.
The outdoor examples use separate sunlight and environment controls
to vary the scene's lighting appearance. The indoor examples adjust
local-source colors and intensities, producing spatially localized
changes on the table, walls, and surrounding objects. These edits
retain the recovered scene geometry and materials and change the
illumination parameters used for rendering. They connect the
material--lighting decomposition evaluated in the benchmarks to
the editable 3D-world representation introduced in the main paper.

\subsection{Kitchen: an example of evidence-guided agent iterations}
\label{sec:supp-kitchen-case}

\begin{figure*}[t]
\centering
\includegraphics[width=\linewidth]{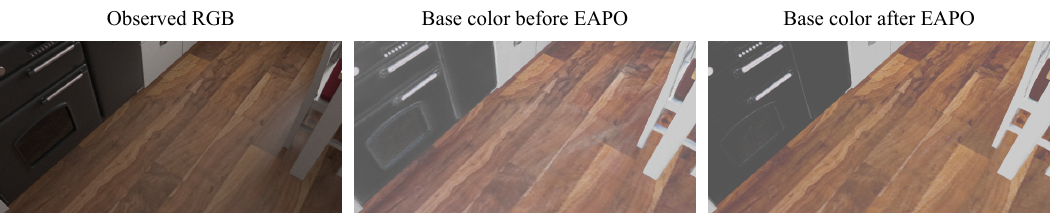}
\caption{Kitchen base-color refinement at the same training camera: observed RGB, recovered base color before EAPO, and recovered base color after EAPO.}
\label{fig:supp-kitchen-material}
\end{figure*}
\begingroup\widowpenalty=10000\clubpenalty=10000

Kitchen proceeds through initialization, two refits (Iter.~1 and
Iter.~2), and EAPO. Scene Analysis initializes illumination and
ordered view groups $G_j$; $(G_j,A)$ requests base-color targets
for a group's views, with $R/M$ denoting roughness/metallicity.
The Planner configures the initial RGB fit, which returns material
renderings to the Evaluator and training feedback to the Planner.
Table~\ref{tab:supp-kitchen-trace} lists the executed loop updates
and the resulting training feedback.

\begin{center}
\captionof{table}{Kitchen agent-loop updates and PBR feedback over all 202 training views.}
\label{tab:supp-kitchen-trace}
\footnotesize
\setlength{\tabcolsep}{2pt}\renewcommand{\arraystretch}{1.10}
\begin{tabular}{@{}lrrrl@{}}
\toprule
Stage & Planned & Done & Cumulative & PBR\\
\midrule
Init. & 4000 & 4000 & 4000 & 26.32 / 0.8829 / 0.03099\\
Iter.~1 & 3000 & 3000 & 7000 & 24.08 / 0.8635 / 0.04398\\
Iter.~2 & 7000 & 7000 & 14000 & 25.80 / 0.8845 / 0.03399\\
\bottomrule
\end{tabular}
\par\smallskip
\parbox{\columnwidth}{\footnotesize Planned and Done denote requested
and completed optimizer updates; PBR lists PSNR/SSIM/MAE.
Iter.~2's logged count of 7,001 includes its initial state and
corresponds to 7,000 completed updates.}
\end{center}

\begin{GaIRCase}
\GaIRCaseHeading{Init.: Scene Analysis input/output}
\GaIRCaseField{input}{posed RGB images; fixed scene geometry}
\GaIRCaseField{output}{illumination initialization; ordered view-group catalog}
\GaIRCaseHeading{Init.: Planner output}
\GaIRCaseField{planned\_steps}{4000}
\GaIRCaseField{loss\_weights [RGB, A, R, M]}{\mbox{[1, 0, 0, 0]}}
\GaIRCaseField{source\_rgb\_lr\_scale}{1}
\end{GaIRCase}

For each attribute, \emph{eligible unassessed views} are training
views not yet assessed for that attribute; the Evaluator samples
20\% of this pool. \emph{Sampled views} are selected for scoring,
\emph{successfully scored views} have returned valid scores, and
\emph{displayed views} are the records shown below.
Here, assessed\_views reports successfully scored views; one
base-color record is displayed per iteration, with ellipses omitting
the others. The separate 25\% RGB overview in P6 supports initial
planning, not attribute diagnosis. Group identifiers follow the
Scene Analysis catalog, independently of image-filename numbers. Base-color scores cover illumination
leakage (ILC), intrinsic color mismatch (ICMC), and material detail
distortion (MDDC). The execution layer sums support scores times
severity degrees, $\sum_j c_jd_j$, for each view.
The Planner combines these scores with visual evidence, fitting
feedback, cached targets, and priors to select group--attribute
requests and fitting parameters. Sample medians are not pass rates
or comparisons over a fixed set of views. Iter.~1 selects five groups per
attribute, activates material supervision, and halves the source-RGB
learning-rate multiplier.

\begin{GaIRCase}
\GaIRCaseHeading{Iter. 1: Evaluator output}
\GaIRCaseField{assessed\_views [A, R, M]}{\mbox{[41, 41, 41]}}
\GaIRCaseField{displayed\_group [catalog]}{$G_{34}$}
\GaIRCaseField{image\_id [A]}{kitchen\_g026\_000187}
\GaIRCaseField{scores [ILC, ICMC, MDDC]}{\mbox{[8, 7, 6]}}
\GaIRCaseField{degrees [ILC, ICMC, MDDC]}{\mbox{[1.5, 1.2, 1.0]}}
\noindent\ldots\par
\GaIRCaseHeading{Iter. 1: Planner input}
\GaIRCaseField{computed\_view\_total}{26.4}
\GaIRCaseField{median\_defect\_score [A, R, M]}{\mbox{[9.50, 4.00, 0.00]}}
\GaIRCaseField{additional\_input}{rendered evidence; fitting feedback; target cache}
\GaIRCaseHeading{Iter. 1: Planner output}
\GaIRCaseField{selected\_request}{$(G_{34},A)$}
\GaIRCaseField{request\_evidence}{Whitening over the wall and chair back weakens the recovered intrinsic colors.}
\GaIRCaseField{new\_groups.A}{\mbox{[34, 9, 8, 19, 25]}}\nopagebreak[4]
\GaIRCaseField{new\_groups.R}{\mbox{[23, 29, 35, 31, 5]}}\nopagebreak[4]
\GaIRCaseField{new\_groups.M}{\mbox{[27, 10, 6, 13, 18]}}
\GaIRCaseField{planned\_steps}{3000}
\GaIRCaseField{loss\_weights [RGB, A, R, M]}{\mbox{[1.15, 0.6, 0.6, 0.5]}}
\GaIRCaseField{source\_rgb\_lr\_scale}{0.5}
\GaIRCaseHeading{Iter. 1: Execution and feedback}
\GaIRCaseField{actions}{generate base-color targets for all views in $G_{34}$ and the other selected group--attribute pairs; update the cache; refit from $B_0$}
\end{GaIRCase}

Iter.~1's PBR feedback becomes Iter.~2's previous-round input.
New diagnoses and retained history guide five further groups per
attribute, a 15\% RGB-weight increase, and a 20\% metallicity-weight
increase. The $A/R$ weights and source learning-rate multiplier
remain unchanged; targets and decisions carry forward.

\begin{GaIRCase}
\GaIRCaseHeading{Iter. 2: Evaluator output}
\GaIRCaseField{assessed\_views [A, R, M]}{\mbox{[33, 33, 33]}}
\GaIRCaseField{displayed\_group [catalog]}{$G_{27}$}
\GaIRCaseField{image\_id [A]}{kitchen\_g016\_000116}
\GaIRCaseField{scores [ILC, ICMC, MDDC]}{\mbox{[8, 4, 8]}}
\GaIRCaseField{degrees [ILC, ICMC, MDDC]}{\mbox{[1.5, 1.0, 1.5]}}
\noindent\ldots\par
\GaIRCaseHeading{Iter. 2: Planner input}
\GaIRCaseField{computed\_view\_total}{28.0}
\GaIRCaseField{median\_defect\_score [A, R, M]}{\mbox{[13.60, 4.00, 3.50]}}
\GaIRCaseField{previous\_training\_PBR}{\mbox{[24.08, 0.8635, 0.04398]}}
\GaIRCaseHeading{Iter. 2: Planner output}
\GaIRCaseField{selected\_request}{$(G_{27},A)$}
\GaIRCaseField{request\_evidence}{A gray-white haze over the tabletop and legs obscures dark material features.}
\GaIRCaseField{new\_groups.A}{\mbox{[27, 10, 40, 37, 1]}}\nopagebreak[4]
\GaIRCaseField{new\_groups.R}{\mbox{[8, 16, 1, 21, 24]}}\nopagebreak[4]
\GaIRCaseField{new\_groups.M}{\mbox{[4, 43, 34, 5, 12]}}
\GaIRCaseField{planned\_steps}{7000}
\GaIRCaseField{loss\_weights [RGB, A, R, M]}{\mbox{[1.3225, 0.6, 0.6, 0.6]}}
\GaIRCaseField{source\_rgb\_lr\_scale}{0.5}
\GaIRCaseHeading{Iter. 2: Execution and feedback}
\GaIRCaseField{actions}{generate base-color targets for all views in $G_{27}$ and the other selected group--attribute pairs; update the cache; refit from $B_0$}
\end{GaIRCase}

Across the same 202 training views, Iter.~2 gains 1.72 dB in PBR
PSNR and reduces MAE by 22.7\% over Iter.~1. The loop ends after
14,000 completed updates because the remaining 1,000 updates cannot
support another refit satisfying the 5,000-update final-round minimum;
this is a budget-feasibility stop, not a PBR-stability stop.
For EAPO, Scene
Analysis reviews source/surface evidence and the Evaluator
summarizes fitting diagnostics. The Planner uses this evidence,
the final scene, and cached targets to set calibration length,
update budget, and material-anchor weights.

\begin{GaIRCase}
\GaIRCaseHeading{EAPO: Planner input}
\GaIRCaseField{start}{final agent-loop output; retained material targets}
\GaIRCaseHeading{EAPO: Planner output}
\GaIRCaseField{total\_updates}{1800}
\GaIRCaseField{lighting\_only\_warmup}{150}
\GaIRCaseField{joint\_variables}{lighting, A, R}
\GaIRCaseField{fixed}{geometry, M}
\GaIRCaseField{material\_anchor\_weights [A, R]}{\mbox{[2.0, 1.5]}}
\GaIRCaseHeading{EAPO: Held-out results (before/after)}
\GaIRCaseField{kd\_PSNR}{19.61 -> 21.20}
\GaIRCaseField{roughness\_PSNR}{20.80 -> 22.91}
\GaIRCaseField{relighting\_PSNR}{22.00 -> 24.79}
\GaIRCaseField{LPIPS}{0.2195 -> 0.1821}
\end{GaIRCase}

EAPO calibrates illumination, then jointly optimizes lighting and
$A/R$ under retained targets. The paired held-out metrics follow
the main-paper protocol and serve only final evaluation.
Figure~\ref{fig:supp-kitchen-material} shows base-color refinement
at a training camera.

\endgroup

\clearpage\onecolumn

\section{Core System Prompts}
\label{sec:supp_c}
We present core excerpts of the system prompts we constructed and used
for the GaIR-Agent experiments, organized by workflow stage.
Table~\ref{tab:supp-prompt-interfaces} summarizes their inputs and outputs.
Repeated interface boilerplate is omitted. Suffixes a and b in
P1, P9, and P10 distinguish the indoor and outdoor configurations.

\begin{center}
\centering\small
\captionof{table}{Inputs and outputs of the displayed agent prompts.}
\label{tab:supp-prompt-interfaces}
\setlength{\tabcolsep}{4pt}\renewcommand{\arraystretch}{1.10}
\begin{tabular}{@{}p{0.20\linewidth}p{0.33\linewidth}p{0.42\linewidth}@{}}
\toprule
Stage & Input & Output\\
\midrule
Scene Analysis (P1--P2) & Training RGB and camera/surface geometry & Indoor source inventory/seeds or outdoor solar-direction prior; ordered view groups\\
Evaluator (P3--P5) & Attribute/RGB pairs with image identifiers & Defect scores and degrees; metallicity gates\\
Planner (P6--P8) & Diagnosis, fitting feedback, targets, and history & Evidence requests; group--attribute tasks; numerical plan\\
EAPO (P9--P10) & Source/material evidence and final loop output & Physical diagnosis and one numerical plan\\
\bottomrule
\end{tabular}
\end{center}

\begin{GaIRPrompt}{P1a. Scene Analysis Agent: indoor source initialization}
\GaIRPromptHeading{Source evidence}
You are the Scene Analysis Agent for GaIR-Agent. Inspect the supplied training RGB images and geometric evidence to initialize illumination. Identify sources that are visibly illuminated or emitting; a lamp shape, bright reflection, or window alone is insufficient. Use attributable light patches, nearby illumination, and agreement across observations. Do not invent invisible fixtures, infer world coordinates from object names, or use held-out observations.\par
\GaIRPromptHeading{Inventory output}
Return only JSON with views in the supplied image order. Each entry contains image\_\allowbreak{}id and objects; objects may be empty. For each object return object\_\allowbreak{}hint, kind (lamp | window | visible\_\allowbreak{}emitter | uncertain), confidence (confident | possible), bbox, observation, actual\_\allowbreak{}illumination (supported | uncertain | not\_\allowbreak{}lit), illumination\_\allowbreak{}evidence, and illumination\_\allowbreak{}bbox. Boxes are tight, nonempty [x0,y0,x1,y1] coordinates normalized to [0,1] from the upper-left corner. object\_\allowbreak{}hint describes position, shape, and nearby objects for cross-view correspondence. illumination\_\allowbreak{}bbox identifies nearby illumination supporting the source. Uncertain or unlit objects are recorded but are not initialization candidates.\par
\GaIRPromptHeading{Source allocation}
Use the supplied cross-view-associated object records. Select candidates with supported illumination and at least two distinct training-view observations. Allocate spatial proxies over the supported emitting or light-admitting region. Explain multiple proxies by source extent and observed distribution; avoid redundant representations and merge supported fragments of one object. Do not prescribe counts from a scene name.\par
Account for every object\_\allowbreak{}id exactly once in allocations or rejected. Return sufficient\_\allowbreak{}evidence, point\_\allowbreak{}light\_\allowbreak{}count, allocations, rejected, and reason. Each allocation contains object\_\allowbreak{}ids, positive integer point\_\allowbreak{}count, and reason; their counts sum to point\_\allowbreak{}light\_\allowbreak{}count. Each rejected entry contains object\_\allowbreak{}id and reason. With insufficient evidence, return sufficient\_\allowbreak{}evidence=false, point\_\allowbreak{}light\_\allowbreak{}count=0, and allocations=[].\par
\GaIRPromptHeading{Image-seed placement}
For each allocation, return exactly point\_\allowbreak{}count seeds on the supported emitting or light-admitting surface inside its supplied object box. Spread seeds over extended sources. Each seed contains image\_\allowbreak{}id, normalized uv=[u,v] in [0,1], and reason; return points and reason. Use only supplied images. The execution procedure lifts these seeds using SAM masks, scene depth, and camera geometry; do not invent world coordinates or perform fitting.\par
\end{GaIRPrompt}

\begin{GaIRPrompt}{P1b. Scene Analysis Agent: outdoor illumination initialization}
\GaIRPromptHeading{Direct-sun surface evidence}
Identify one to three small, approximately planar patches that the training RGB supports as diffusely illuminated by direct sunlight. Use cast shadows and lit/shaded faces. Exclude sky, glass, specular highlights, ambiguous bright materials, shadow boundaries, and patches mixing orientations. Brightness alone is insufficient. Return no patches when none are supported.\par
For each patch return description, direct\_\allowbreak{}sun\_\allowbreak{}supported, confidence, reason, and box\_\allowbreak{}xyxy=[x0,y0,x1,y1] normalized to [0,1000]. Supplied reconstruction depth provides the surface-normal evidence; do not use ground-truth illumination or held-out observations.\par
\GaIRPromptHeading{Geometry-conditioned solar direction}
Infer the direction from a surface toward the sun using RGB, shadows, directly lit surfaces, and supplied camera-coordinate outward normals. For a directly sunlit patch, its outward normal dotted with this direction must be positive. Ambient illumination does not establish direct-sun support.\par
Camera axes are +X right, +Y down, +Z forward. Azimuth is atan2(X,Z): 0 degrees ahead, +90 right, -90 left, and $\pm180$ behind. Elevation is asin(-Y), positive upward. Use the normals to resolve front/back ambiguity; do not reinterpret camera-coordinate vectors as world-coordinate vectors.\par
\GaIRPromptHeading{Output}
Return supported (Boolean), horizontal\_\allowbreak{}deg [-180,180], vertical\_\allowbreak{}deg [-89,89], confidence [0,1], uncertainty\_\allowbreak{}deg [5,180], evidence, and conflicts. Return supported=false when unresolved. The result is an illumination-initialization prior, not a precise solar measurement.\par
\end{GaIRPrompt}

The geometric execution stage transforms the accepted solar direction to
world coordinates. Source RGB and sky initialization retain the supplied
$B_0$ configuration before numerical calibration.

\begin{GaIRPrompt}{P2. Scene Analysis Agent: ordered view grouping}
\GaIRPromptHeading{Path review}
Geometry proposes candidate camera paths. Assess their shared semantic content for group-level material-target generation. The RGB views are unordered; filename indices are identifiers, not timestamps. Seek a smooth trajectory supported by measured mutually visible surfaces and a common identifiable physical object or surface.\par
Inspect each adjacent pair. Keep a link only when the same actual object or surface is recognizable in both views and the transition is useful. Split when targets differ or correspondence is doubtful. Similar windows or repeated structures do not establish the same physical surface. Illumination and exposure changes alone do not change material identity. Use supplied distance, rotation, and overlap measurements; never invent geometric support or optimize group count as a goal.\par
\GaIRPromptHeading{Output}
Return shared\_\allowbreak{}target and edges in the supplied edge order. Each edge contains edge\_\allowbreak{}id, same\_\allowbreak{}physical\_\allowbreak{}target, keep, confidence, and reason. Preserve edge\_\allowbreak{}id; same\_\allowbreak{}physical\_\allowbreak{}target and keep are Boolean, and confidence is in [0,1]. Geometry checks and semantic decisions jointly determine retained links.\par
\GaIRPromptHeading{Singleton association}
Compare a view without an accepted trajectory with the supplied group anchors. Associate it only when the same physical target and sufficient common material area are visible; otherwise retain a singleton. Similar appearance is insufficient, and an association does not assert a continuous trajectory. Return choice (a supplied group index or -1), same\_\allowbreak{}physical\_\allowbreak{}target, confidence, and reason. The final manifest assigns each training view once, preserves generation order, and distinguishes trajectories, target associations, and singletons. Later requests use these established group identities.\par
\end{GaIRPrompt}

\begin{GaIRPrompt}{P3. Evaluator Agent: base-color diagnosis}
\GaIRPromptHeading{Role and evidence}
Independently score the paired image identified by image\_\allowbreak{}id. The left image is illumination-separated base color in sRGB; the right is observed RGB at the same camera. Ignore invalid pixels marked RGB (255,0,255), their mixed boundary pixels, and corresponding RGB locations. Do not consult optimization history, select supervision, or adjust parameters.\par
\GaIRPromptHeading{Scoring}
For each defect, return integer observational-support score c in [1,10]: 1-2 no clear evidence; 3-4 uncertain suspicion; 5-6 some support; 7-8 clear evidence; 9-10 nearly certain. Return degree d in [1.0,2.0]: 1.0 for an ordinary supported defect, approaching 2.0 for widespread or severe defects in important regions. Intermediate degrees are allowed. Affected area does not replace evidential support; degree must not amplify speculation.\par
\GaIRPromptHeading{Defects}
ILC (illumination leakage): albedo retains illumination gradients, cast shadows, or shadow boundaries visible in RGB.\par
ICMC (intrinsic color mismatch): material hue or color remains implausible after accounting for observed illumination. Normal brightness changes from illumination removal are not errors.\par
MDDC (material detail distortion): genuine material texture or object boundaries are lost, blurred, misplaced, or invented. Correctly removed shadows and highlights are not lost material details.\par
\GaIRPromptHeading{Output}
Return only image\_\allowbreak{}id, scores, and degrees. Both scores and degrees contain exactly ILC, ICMC, MDDC. Preserve image\_\allowbreak{}id. Do not return totals, null values, or explanations. The caller computes the total as the sum of score times degree; lower totals indicate less defect evidence.\par
\end{GaIRPrompt}

\begin{GaIRPrompt}{P4. Evaluator Agent: roughness diagnosis}
\GaIRPromptHeading{Role and scoring}
Independently score the paired prediction/RGB image. Predicted roughness is raw grayscale, black=0 and white=1, without gamma conversion. Ignore invalid magenta pixels, their blended boundaries, and corresponding RGB locations. Do not use history, choose supervision, or assume a later round is better.\par
For each defect return score [1,10]: 1-2 no clear evidence; 3-4 uncertain suspicion; 5-6 some support; 7-8 clear evidence; 9-10 nearly certain. Degree is [1.0,2.0], ordinarily 1.0 and approaching 2.0 only for extensive or severe supported defects.\par
\GaIRPromptHeading{Defects and evidence}
RUC (roughness underestimation): a corresponding surface exhibits diffuse behavior or broad, soft highlights, but predicted roughness is visibly too low.\par
ROC (roughness overestimation): a corresponding surface exhibits sharp specular reflections or narrow highlights, but predicted roughness is visibly too high.\par
Separate lighting, viewing direction, and macroscopic texture from microfacet evidence. RGB brightness, color texture, and cast shadows are not roughness values. Rough surfaces need not be pure white, nor smooth surfaces pure black. Mid-gray, object category, rich color texture, or absent highlights alone do not establish defects.\par
Locate a specific surface and directional contradiction. Without a clear location, use 1-2. Category-based or no-highlight conjectures alone support at most 3-4. Scores above 4 require spatial correspondence and evidence ruling out an obvious lighting/viewpoint explanation. RUC and ROC need independent regional evidence; do not give both high scores for opposite explanations of one uniform surface.\par
\GaIRPromptHeading{Output}
Return only image\_\allowbreak{}id, scores, and degrees. Both scores and degrees contain exactly RUC and ROC. Preserve image\_\allowbreak{}id; return no total, explanation, or null value.\par
\end{GaIRPrompt}

\begin{GaIRPrompt}{P5. Evaluator Agent: metallicity diagnosis}
\GaIRPromptHeading{Independent evidence gates}
Score the paired raw-metallicity/RGB image independently. Metallicity uses black=0, white=1, without gamma or pseudocolor. Exclude invalid magenta regions, blended boundary pixels, and corresponding RGB locations. Do not use history or choose supervision.\par
Set rgb\_\allowbreak{}has\_\allowbreak{}metal=1 only for clear visible exposed metal in valid RGB; otherwise 0. Brightness or highlights alone are insufficient. Glass, water, plastic, and painted surfaces are not automatically exposed conductors.\par
Set metallic=1 only for a clear contiguous white or nearly white prediction on a valid object surface; otherwise 0. Dark or mid-gray, faint texture, isolated noise, and boundary mixtures do not establish this response. Do not reinterpret exposure. The two gates are independent: RGB metal does not imply a predicted response, and a black prediction does not imply no metal in RGB.\par
\GaIRPromptHeading{Defects}
MOC (metal omission): visible metal in RGB corresponds to black or nearly black prediction in multiple regions or a substantial metal region. Small isolated areas, uncertain identity/correspondence, or merely being less than white do not support a high score.\par
FMC (false metallic response): a clear white or nearly white prediction on a valid object corresponds to nonmetal in RGB. Dark gray, mid-gray, and invalid boundaries are not positive evidence.\par
\GaIRPromptHeading{Branch scores}
(rgb\_\allowbreak{}has\_\allowbreak{}metal, metallic) = (1,1): MOC in [1,10], FMC in [1,10].\par
(1,0): MOC in [1,10]; FMC=0 and its degree=1.\par
(0,1): MOC=0 and its degree=1; FMC in [1,10].\par
(0,0): both scores=0 and both degrees=1.\par
For MOC, 1-2 means no clear evidence, 3-4 uncertain identity/correspondence/extent, 5-6 some substantial omission evidence, 7-8 clear evidence, 9-10 nearly certain. For FMC, 1–2 no clear evidence; 3–4 uncertain suspicion; 5–6 some evidence; 7–8 clear evidence; 9–10 nearly certain. Each applicable degree is in [1,2], ordinarily 1, approaching 2 for extensive or severe supported defects. Zero scores are reserved for the gate exclusions; do not replace an applicable low-support 1 with 0.\par
\GaIRPromptHeading{Output}
Return only image\_\allowbreak{}id, rgb\_\allowbreak{}has\_\allowbreak{}metal, metallic, scores, and degrees. Both gates are integer 0 or 1, not Boolean. scores and degrees contain exactly MOC and FMC. Preserve image\_\allowbreak{}id; return no totals, explanations, or nulls. Verify every value against its gate branch.\par
\end{GaIRPrompt}

\begin{GaIRPrompt}{P6. Planner Agent: reading scene and fitting evidence}
\GaIRPromptHeading{Initial RGB overview}
Inspect every image in the supplied initial overview, sampled from 25\% of training RGB views. Record scene complexity, detail, material diversity, shadows, and coverage using visible facts. Return views with image\_\allowbreak{}id, complexity (low/medium/high), detail (low/medium/high), and observation in supplied order. No fitted PBR measurements exist yet.\par
After reading all pages, choose the initial RGB plan using the observations, inventory, and bounds. Consider complexity and coverage together; do not scale steps mechanically with view count. Set labels=[] and all material-supervision weights to zero. Use the initial-plan schema without subsequent-round label\_\allowbreak{}evidence or self\_\allowbreak{}check. Include this fit in the cumulative budget.\par
\GaIRPromptHeading{Current attribute evidence}
Read the supplied paired attribute/RGB pages, scores, previous plans, training trends, and all-training-view PBR means. Bind entries by image\_\allowbreak{}id; shuffled display order is not rank. Count images separately from groups identified by prefix\_\allowbreak{}id. Do not rescore the Evaluator outputs.\par
For every image return evidence containing image\_\allowbreak{}id, attribute, and one concise observation. Correctly removed illumination is not lost albedo detail. A dark metallicity prediction must be distinguished from the RGB metal gate and MOC/FMC evidence. Lower scores mean less defect evidence. A subset median is not a pass rate, and displayed examples do not establish whole-round stopping.\par
\GaIRPromptHeading{Focused evidence request}
Read proposed parameter changes in base\_\allowbreak{}draft and select at most six distinct evidence\_\allowbreak{}catalog keys. Prioritize required\_\allowbreak{}comparison\_\allowbreak{}keys when available. Material-weight questions use attribute/RGB evidence; RGB-fitting questions use PBR/RGB; steps and learning rates use trends plus relevant images. Each question names the current parameter value, signal, and observation that would support a change.\par
Return requests (evidence\_\allowbreak{}key, question) and focus only. These requests inspect existing evidence: they do not generate targets, render new images, or enlarge the supervision candidate set. After PBR degradation, inspect recently increased material weights before rejecting a backoff.\par
\end{GaIRPrompt}

\begin{GaIRPrompt}{P7. Planner Agent: supervision and next-round plan}
\GaIRPromptHeading{Evidence and group selection}
Select additional group-attribute supervision from current Evaluator evidence, optimization experience, retained targets, and remaining budget. Candidate pairs exclude active cached targets. Only select groups represented by visible evidence for the same attribute. Do not borrow candidates across attributes, expand to unseen groups, or duplicate an active pair. A group may receive albedo and roughness in different rounds as distinct tasks.\par
Consider defect support and severity, corroboration across visible views, attribute specificity, and coverage of distinct problems. Multiple group views provide corroboration, not automatic severity. Supervision extends to the complete ordered group established by Scene Analysis; do not claim all its views are defective. same-group comparison evidence informs parameters without enlarging the current candidate set.\par
Respect the supplied task bounds and eligible inventory. Do not invent candidates or duplicate tasks to satisfy a count. Do not add metallicity when its supplied all\_\allowbreak{}zero flag is true; a zero median, a passing subset, or metallic=0 alone is not equivalent to that flag.\par
\GaIRPromptHeading{State, updates, and termination}
Use previous\_\allowbreak{}judge.plan as the reference executed settings. Every refit resets trainable parameters and optimizer state to B\_\allowbreak{}0; targets and decision history persist. All training views remain in RGB fitting, and a missing target disables only its material term.\par
Read protocol\_\allowbreak{}contract, termination\_\allowbreak{}check, and step\_\allowbreak{}bounds using actual completed updates. The cumulative limit is 15,000 including the initial RGB fit, excluding EAPO; each round uses at most 10,000 and the final loop round at least 5,000. Respect the remaining budget.\par
A sampled view passes only when its defect total is strictly below 14 for albedo, 14 for roughness, or 12 for metallicity. Early termination requires at least 80\% passing for each attribute in the complete current-round sample. Consecutive all-training-view PBR means must simultaneously change by at most 2\% in absolute relative MAE, 0.004 in absolute SSIM, and 0.15 dB in absolute PSNR. Do not replace these statistics with displayed-subset results.\par
\GaIRPromptHeading{Numerical draft and output}
An inactive attribute has weight zero; an already supervised attribute has weight at least 0.25 within supplied maxima. Retain its targets when changing weights. Choose only solver-supported parameter groups, effective learning rates, steps, and constant/cosine schedules within the schema bounds.\par
Return the complete plan with phase, labels, label\_\allowbreak{}evidence, self\_\allowbreak{}check, steps, loss\_\allowbreak{}weights, lr\_\allowbreak{}multipliers, schedule, and reason. Each labels entry has a matching label\_\allowbreak{}evidence entry in the same order: prefix\_\allowbreak{}id, attribute, same-group/same-attribute image\_\allowbreak{}ids, and concise reason. Compute task counts and active\_\allowbreak{}attributes from actual selections plus retained supervision. Keep input-inventory counts distinct from selected counts; verify eligibility, nonduplication, weights, and remaining updates.\par
\end{GaIRPrompt}

\begin{GaIRPrompt}{P8. Planner Agent: fitting priors and plan consistency}
\GaIRPromptHeading{Fitting priors}
Integrate base\_\allowbreak{}draft, preceding executed settings, requested images, and optimization trends. The following factors and increments are references, not fixed answers or a discrete action set; choose evidence-supported continuous values within bounds.\par
1. Detail: poor SSIM, high MDDC, and decreasing tail PBR loss support a longer fit, for example 1,000 more updates, and additional albedo coverage within budget.\par
2. Persistent supervised defects: if PBR has not clearly degraded, inspect before/after evidence and consider stronger attribute supervision, with factor 2 as a reference, plus additional coverage. RGB includes illumination and is not material ground truth.\par
3. PBR degradation after a material-weight increase: first consider backing off that recently increased weight, with factor 0.8 as a reference, while retaining its targets. Declining requires specific counterevidence; persistent material defects alone are insufficient.\par
4. Dynamics: oscillating tail loss suggests lowering relevant learning rates, with factor 0.5 as a reference. A plateau with tiny parameter updates may support a moderate increase, e.g., factor 1.25. Different parameter groups need not share a factor; across-view loss variability alone does not establish temporal instability.\par
5. Parameter specificity: inspect illumination for lighting/color errors, albedo for intrinsic color/detail, roughness for highlight inconsistencies, and metallicity for conductor errors. Use only supported parameter groups.\par
6. Objective balance: when PBR degrades without an attributable recent material-weight increase, consider higher PBR weight, with factor 1.25 as a reference. Without clear RGB degradation, persistent supervised defects may support lower PBR weight, e.g., factor 0.8. Do not lower PBR weight as a response to RGB degradation or suppress all material constraints to reduce RGB error.\par
\GaIRPromptHeading{Parameter accounting}
Preserve generated targets and valid label choices. For every parameter, parameter\_\allowbreak{}review records previous and proposed values, kept if equal and changed otherwise, plus a short evidence-based reason. Copy every proposed value into the matching plan field.\par
For each triggered\_\allowbreak{}rules entry, rule\_\allowbreak{}responses records not\_\allowbreak{}triggered, adopted, adapted, or declined. A declined reference intervention does not imply an unchanged parameter. Match all responses to actual values and directions; intended effects are not observed improvements.\par
\GaIRPromptHeading{Consistency review and output}
Return parameter\_\allowbreak{}review, rule\_\allowbreak{}responses, and plan. Internal Planner review then checks explanations against fact\_\allowbreak{}catalog: values, directions, attributes, time references, counts, and statistical scope. The fact-check call returns checked\_\allowbreak{}paths and findings with actual quotations and relevant fact IDs; it introduces no additional agent.\par
Integrate supported findings using the complete plan as the editing base. Keep valid numerical values unless a hard constraint is violated; a wording correction alone does not require numerical changes. Apply corrections to all affected explanation fields, not only a review note. Return parameter\_\allowbreak{}review, rule\_\allowbreak{}responses, plan, and review, with the complete consistent plan. Do not claim outcomes of an unexecuted fit.\par
\end{GaIRPrompt}

\begin{GaIRPrompt}{P9a. Indoor EAPO: source review and physical diagnosis}
\GaIRPromptHeading{Scene analysis agent}
Review training RGB and marked candidate source regions. Classify every supplied source group once by surface\_\allowbreak{}role: emissive\_\allowbreak{}surface (visibly luminous surface), open\_\allowbreak{}aperture (unobstructed light-admitting opening), passive\_\allowbreak{}blocker (blind, curtain, rail, bracket, or passive occluder), passive\_\allowbreak{}surface (ordinary surface carrying reflected illumination), or uncertain.\par
Use identity, visible structure, and cross-observation agreement. Bright highlights, clipped regions, and smooth illumination gradients do not prove emission. Do not infer an unseen strip light solely from ceiling glow. A passive visible surface may coexist with an illumination proxy. Return groups containing the supplied group identifier, surface\_\allowbreak{}role, confidence (high/medium/low), and reason; add no groups.\par
\GaIRPromptHeading{Evaluator agent}
Diagnose material and illumination discrepancies from training material panels, PBR aggregates, optimization trends, active-target counts, and Scene Analysis observations. Preserve checkpoint identity and temporal order. Selected high-error panels are examples, not population means; generated targets are supervision priors, not ground truth.\par
Inspect residual shading in base color, noisy or inconsistent roughness, illumination mismatch, material-lighting compensation, and visible emission assigned to ordinary surfaces. Interpret improvement, oscillation, or stagnation jointly with visual evidence. Identify ordinary surfaces requiring attention and distinguish observations from interpretations.\par
Return albedo\_\allowbreak{}error, roughness\_\allowbreak{}error, lighting\_\allowbreak{}error, material\_\allowbreak{}lighting\_\allowbreak{}leakage, and source\_\allowbreak{}surface\_\allowbreak{}risk, each low | medium | high; also return ordinary\_\allowbreak{}surface\_\allowbreak{}observations, training\_\allowbreak{}trend\_\allowbreak{}interpretation, and optimization\_\allowbreak{}priorities as concise strings. Do not select parameters, change the physical model, or use held-out metrics.\par
\end{GaIRPrompt}

\begin{GaIRPrompt}{P9b. Outdoor EAPO: source review and physical diagnosis}
\GaIRPromptHeading{Scene analysis agent}
Review the supplied training panels. Describe passive surfaces, direct sunlight and sky illumination, reflected sky or sunlight, and material-lighting ambiguities. Bright glass or windows alone do not establish emission. Return surface\_\allowbreak{}observations, lighting\_\allowbreak{}observations, and material\_\allowbreak{}ambiguities as concise strings. Do not select parameters or change geometry or transport.\par
\GaIRPromptHeading{Evaluator agent}
Use the training material panels, PBR statistics, optimization trends, active-target counts, and Scene Analysis observations. Preserve checkpoint identity and temporal order. Inspect residual shading in base color, noisy or inconsistent roughness, illumination mismatch, and material-lighting compensation. Relate improvement, oscillation, or stagnation to the visual evidence. Generated targets are supervision priors, not ground truth.\par
Return albedo\_\allowbreak{}error, roughness\_\allowbreak{}error, lighting\_\allowbreak{}error, and material\_\allowbreak{}lighting\_\allowbreak{}leakage, each low | medium | high; also return observations, training\_\allowbreak{}trend, and priorities as concise strings. Use only supplied training evidence, without held-out metrics or an optimization plan.\par
\end{GaIRPrompt}

\begin{GaIRPrompt}{P10a. Indoor EAPO: one-time physical-optimization plan}
\GaIRPromptHeading{Starting point and model}
Use Scene Analysis observations, Evaluator diagnosis, training PBR statistics/trends, material examples, active targets, and the numerical reference to select one complete EAPO plan. Start from the designated final agent-loop checkpoint with retained material targets, not B\_\allowbreak{}0. The plan is executed once.\par
Keep geometry, normals, data, material encoding, transport, and evaluation fixed. Begin with illumination-only warm-up, then jointly optimize illumination, base color, and roughness. Keep metallicity, source positions, and angular emission lobes fixed. Warm-up is included in total EAPO steps, separate from the agent-loop budget.\par
The prescribed solver separates visible emission from proxy illumination, adds one secondary interaction sampled with 16 cosine directions, and uses bounded source-RGB corrections, material anchors, and edge-aware roughness regularity. Its cosine schedule ends at 0.2 of the initial learning rates. Select numerical parameters, not a renderer.\par
\GaIRPromptHeading{Fitting priors}
Use the reference as a starting point, not a mandatory recipe. Stable fitting favors moderate rates and budgets. Extra updates, larger rates, or stronger regularization need support from residuals and trends. Material anchors constrain absorption of RGB residuals into material appearance; balance their strengths against the supplied target evidence.\par
Choose counterevidence\_\allowbreak{}mode from source-surface evidence: all\_\allowbreak{}outside rejects visible out-of-mask observations when assigning a surface to a source group; dim\_\allowbreak{}only uses dark out-of-mask observations as counterevidence while retaining support for bright apertures omitted by incomplete masks. Do not choose by scene name.\par
\GaIRPromptHeading{Numerical output}
Return one complete JSON plan with these allowed ranges; all numbers are finite and warmup\_\allowbreak{}steps \textless{} steps:\par
steps: 1200-2400, integer multiple of 200.\par
warmup\_\allowbreak{}steps: 100-300, integer multiple of 50.\par
learning\_\allowbreak{}rates: albedo [0.00075,0.003]; roughness [0.0004,0.0015]; environment\_\allowbreak{}delta [0.0005,0.002]; emitter\_\allowbreak{}emission [0.001,0.006]; emitter\_\allowbreak{}reflection [0.0003,0.0018]; source\_\allowbreak{}gain [0.001,0.006].\par
anchor\_\allowbreak{}weights: albedo [1.0,3.0]; roughness [0.5,2.0].\par
roughness\_\allowbreak{}tv [0.005,0.04]; light\_\allowbreak{}prior [0.005,0.03]; env\_\allowbreak{}tv [0.005,0.03]; counterevidence\_\allowbreak{}mode (all\_\allowbreak{}outside | dim\_\allowbreak{}only); reason (nonempty evidence-based string).\par
Choose every required field explicitly. Do not use held-out images, validation/test scores, or desired benchmark outcomes. Do not propose another loop round or alter the prescribed transport mechanism.\par
\end{GaIRPrompt}

\begin{GaIRPrompt}{P10b. Outdoor EAPO: one-time physical-optimization plan}
\GaIRPromptHeading{Starting point and model}
Use Scene Analysis observations, Evaluator diagnosis, training statistics and trends, retained material targets, and the numerical reference to choose one complete plan. Start from the designated final agent-loop output, not $B_0$. Execute the plan once with geometry, normals, data, material encodings, transport, sample counts, and evaluation fixed.\par
Begin with illumination-only warm-up; then jointly optimize sun--sky illumination, base color, roughness, and metallicity. Base color and roughness use bounded physical coordinates; metallicity retains its native sigmoid-logit parameterization. Solar direction, source gain, and environment corrections are controlled by solar\_\allowbreak{}pose, source\_\allowbreak{}gain, and environment\_\allowbreak{}delta. Preserve the separate diffuse/specular sky-visibility computation. The prescribed outdoor model does not use the indoor one-bounce term. Warm-up is included in total EAPO updates, which are separate from the agent-loop budget.\par
\GaIRPromptHeading{Numerical output}
Return one complete JSON object. All values are finite and warmup\_\allowbreak{}steps $<$ steps.\par
steps: 1500--3000, integer multiple of 250.\par
warmup\_\allowbreak{}steps: 250--500, integer multiple of 250.\par
learning\_\allowbreak{}rates: albedo, roughness, metallic, environment\_\allowbreak{}delta, source\_\allowbreak{}gain, and solar\_\allowbreak{}pose, each 0.5--1.5 times its supplied reference value; all six groups are active after warm-up.\par
anchor\_\allowbreak{}weights: albedo and roughness, each 0.5--2.0 times its reference. roughness\_\allowbreak{}tv, light\_\allowbreak{}prior, pose\_\allowbreak{}prior, metallic\_\allowbreak{}anchor\_\allowbreak{}weight, and sky\_\allowbreak{}rgb\_\allowbreak{}weight: each 0.5--2.0 times its reference. Include consensus\_\allowbreak{}anchor\_\allowbreak{}weight in the same relative range only when the supplied fixed configuration enables material\_\allowbreak{}consensus.\par
\GaIRPromptHeading{Fitting priors and reason}
Use the scene's numerical reference as a starting point, not a mandatory recipe. Larger rates, budgets, or regularization strengths require support from the residuals and optimization trends. Return a nonempty evidence-based reason with every required numerical field. Do not substitute indoor values, use held-out scores, propose another loop round, or change the prescribed physical mechanism.\par
\end{GaIRPrompt}